\documentclass{article}
\usepackage[T1]{fontenc}
\usepackage{microtype}
\usepackage{graphicx}
\usepackage{subcaption}
\usepackage{booktabs}
\usepackage{hyperref}

\usepackage[preprint]{icml2026}

\usepackage{amsmath}
\usepackage{amssymb}
\usepackage{mathtools}
\usepackage{amsthm}

\theoremstyle{plain}
\newtheorem{theorem}{Theorem}[section]

\newtheorem{corollary}[theorem]{Corollary}
\theoremstyle{definition}

\icmltitlerunning{
  Layer Dynamics in the Steady State of SGD}

\begin{document}

\twocolumn[
  \icmltitle{Layer Dynamics in the Steady State of SGD}

  \begin{icmlauthorlist}
    \icmlauthor{Jun Li}{inst}
  \end{icmlauthorlist}
  \icmlaffiliation{inst}{School of Computer Science, Australian Artificial Intelligence Institute, Faculty of Engineering and IT, University of Technology Sydney}
  \icmlcorrespondingauthor{Jun Li}{Jun.Li@uts.edu.au}

  \icmlkeywords{stochastic gradient descent, gradient noise, layer Jacobian}

  \vskip 0.3in
]

\printAffiliationsAndNotice{}

\begin{abstract}

Stochastic gradient descent (SGD) has been modeled
by stochastic differential equations (SDEs), which
describe how the parameter distribution evolves.
In a deep neural
network (DNN), signals are processed through layers,
so the effect of SGD noise on each layer, and how
the layers interact, are of interest.

This work studies how the gain of each layer,
a measure of the average amplification of its inputs,
responds to perturbations of the weights.
We show that minibatch noise tends to
lower the gains, while isotropic noise tends to raise them.
We then derive how the noise
sets the gains in the steady state of SGD
and use it as a model of a network after long training.
In this steady state, the gains of coupled layers
turn around each other in cycles, at a rate set by
the commutator of the noise covariance and the
Hessian (no turning occurs when they commute).

The theory is verified on small models
in prepared steady states, including manipulations
of the noise. On larger networks such as ResNet-18,
where the Hessian cannot be
computed, the gains can still be measured from
the singular values of the weights, and they keep
turning in cycles after the common training metrics
have saturated. We
also discuss implications for generalization and
quantization.

\end{abstract}

\section{Introduction}

Stochastic gradient descent (SGD)
is the most commonly used optimizer family
for training neural networks.
The training dynamics
of SGD is often modeled using
a stochastic differential equation (SDE)
\citep{Li2017,Mandt2017},
\begin{equation}
  d\theta = -\nabla_\theta L(\theta) dt + \sigma I dB ,
  \label{eq:sgd_brownian}
\end{equation}
where $\theta$ denotes the parameters, $L$ is the loss,
$\sigma>0$ is the strength of the noise, and
$dB$ is the increment of a standard Brownian motion.
In this form the noise is isotropic Gaussian noise
in the space of the parameters.
Follow-up work has explored non-isotropic and non-Gaussian noise
to better capture the behavior of SGD during training
\citep{Chaudhari2018,Zhu2019,Simsekli2019,Xie2021,BenArous2025}.

On the other hand, in modern learning systems,
the most successful
computational architectures
are deep neural networks (DNNs), which are
multi-stage (layered)
pipelines of signal processing.
It is therefore necessary to
study such models layer by layer.
For example, work on
signal propagation in DNN ensembles
treats
the layers as stochastic amplifiers,
and links the expected gains of the layers
to the ability to process information from input
data or to let through the supervision signals
\citep{Poole2016,Schoenholz2017}.

In this paper, we analyze how the noise of SGD
changes the gain of each layer during training,
and hence alters how the network processes signals.
We first relate the distribution of the noise
to the change of the spectrum of
a layer and hence the change of its gain.
As minibatch noise changes the weights
along the directions spanned by the layer inputs,
we are able to show that minibatch
SGD tends to lower the gain of the layers.
In contrast, isotropic noise
can raise the gain,
and the condition for this generally holds
in practical scenarios.
So in common settings,
two distributions of noise of the same size
have opposite effects on the gain of a layer.

We then take the steady state of the
weight distribution
during SGD as a model of a network after
long training.
In a steady state,
the noise and the mean gradient balance each other
in their effect on the gain
of each layer.
We show that the average gain of
a system driven by the noise
and otherwise decoupled
is set by the covariance of the noise
and the Hessian of the loss at a minimum,
and that the directions in which the loss is flat
contribute most to it.

We further carry the analysis
to layers in a DNN,
and show that in the steady state under SGD,
the gains of different layers
are coupled and turn around each other
in cycles.
We measure this coupling by the
expected signed area that the gains of
two layers sweep per unit time.
The expected signed area
is non-zero when the two
layers are coupled and
in the steady state,
the gains of the two layers
relax at different speeds after perturbation by the noise.
Specifically,
we prove that the gains generally turn
when the covariance of the noise
and the Hessian do not commute.
This is in general the case for
minibatch noise.
Hence the layer gains undergo
cyclic movements
while the weight distribution
remains steady.
Isotropic noise, on the other hand,
has a covariance proportional to the identity,
and produces no turning.

We perform experiments to validate the theory.
We prepare small synthetic models and tasks,
so that the conditions of the theory are satisfied
and directly measurable (e.g. computing the Hessian).
The results verify the theory.
We also perform counterfactual experiments
by manipulating the noise distributions
with respect to the Hessian to test the theory's
predictions.
When we inject noise whose covariance
does not commute with the Hessian,
the gains turn
at the rate and in the direction
that the theory predicts,
and they stop turning when the covariance commutes with it,
demonstrating the causal role of the
noise in shaping the dynamics of the
layers.
In networks where Hessians are not directly
computable, the steady-state
theory still provides a useful model of the
dynamics under SGD.
The gains of the layers can still be measured from the
singular values of the weight matrices.
On DNNs, including ResNet-18 trained on CIFAR-10,
the cyclic behavior of the layer gains
can still be observed
after the common training metrics have saturated.
The behavior is consistent
across varying architectures and
settings.

We make observations and
discuss two practical indications of the proposed theory.
In quantization, rounding the weights introduces noise
along all directions, like an isotropic noise source.
We test a scheme where after rounding
SGD steps are continued before the final quantization.
The ``pre-quantization'' step is almost
cost-free, while in our test it significantly improves the
final quantization performance.
Using the layer gains, we investigate
the learning behavior of a model.
In grokking \citep{Power2022},
where a network generalizes
long after its training accuracy has saturated,
the measured gains start to
drop fast in the same period
when the test accuracy rises.
So the theory provides useful perspectives for understanding
the learning dynamics and for improving practical training.

\section{Related Work}

\paragraph{SDE models and the shape of the noise.}
SGD has been modeled by stochastic modified equations \citep{Li2017}
and, near a minimum, by an Ornstein--Uhlenbeck process
\citep{Mandt2017}.
In these models the size of the noise is set by
the ratio of the learning rate to the batch size
\citep{Jastrzebski2018,Smith2018},
and its shape also matters:
noise whose covariance follows the curvature of the loss
leaves sharp minima faster than isotropic noise
\citep{Zhu2019,Xie2021}.
Minibatch noise and isotropic noise can even act differently.
Along a rescaling symmetry of the loss,
SGD balances the norms of two groups of parameters
while isotropic noise lets them diverge \citep{Ziyin2025},
and in a quadratically parameterized model,
SGD with label noise finds the sparse solution
and isotropic Gaussian noise does not \citep{HaoChen2021}.
In deep networks,
the noise of SGD is conjectured to regularize the norm of the Jacobian
with respect to the parameters
\citep{Andriushchenko2023,DAngelo2024},
and it lowers the ranks of the weight matrices
\citep{Galanti2022,Varre2024}.
Under isotropic noise, the SDE of the singular values of a weight matrix
spreads them apart \citep{Olsen2025},
but it gives no sign for minibatch noise.
The gain of a layer is not a coordinate along a symmetry,
and we derive the sign of the effect of each kind of noise on it:
minibatch noise lowers it and isotropic noise raises it.

\paragraph{Steady states and probability currents.}
When the noise is not isotropic,
the steady state of SGD can carry a probability current
\citep{Chaudhari2018}.
For a linear diffusion,
the current comes from an antisymmetric part of the dynamics
that vanishes when the noise covariance commutes with the Hessian
\citep{Kwon2005,Gross2024},
and it appears as the area that the trajectory encloses
in the plane of two coordinates \citep{Ghanta2017}.
\citet{Adhikari2023} gave the rate of this circulation for SGD
through the commutator of the Hessian
and the stationary covariance of the parameters,
and measured it between pairs of parameters
in models with up to $490$ parameters.
\citet{Kunin2023} assume a noise covariance proportional to the Hessian,
which commutes with it and removes the current among the weights,
so the oscillations they observed in ResNet-18
lie in planes of position and velocity.
The minibatch covariance follows the Hessian only approximately,
and its part that does not commute with the Hessian
drives a current among the weights themselves.
We show that this current appears between the gains of two layers,
with a rate given by the formula of \citet{Adhikari2023}.
The gains can be measured from the singular values of the weights,
also in networks where the eigenvectors of the Hessian
cannot be computed.

\paragraph{Layers and cycles in training.}
The norms of the layers can change in cycles during training.
With batch normalization and weight decay,
the norm of the scale-invariant weights changes periodically
and the loss spikes,
also under full-batch gradient descent \citep{Lobacheva2021}.
Under adaptive optimizers,
the norm of the last layer grows in cycles that end in loss spikes,
and these cycles do not appear with SGD \citep{Thilak2022}.
Loss spikes have also been explained by the stability limit of the step size
\citep{Cohen2021}
and, in SGD, by catapults \citep{Zhu2024}.
In these works a norm or the loss changes in time,
and the gain of a layer differs from its norm.
In contrast, the circulation studied here
is a signed rotation between the gains of two layers,
set by the part of the noise that does not commute with the Hessian,
and at a fixed learning rate it falls as the batch grows.

\section{Layer Dynamics}

The $l$-th layer of the network is defined
as
\begin{align}
z_l &= W_l x_{l-1}, \qquad
x_l = \phi(z_l), \\
\textrm{and } J_l(x) &= D_l(x) W_l
\label{eq:layer_jacobian}
\end{align}
where $W_l \in \mathbb R^{n_l \times n_{l-1}}$
is the weight matrix (bias is omitted in the analysis),
$\phi$ is the activation function.
The network parameters are collected in $\theta = \{W_l\}_l$.
$J_l(x)$ is the Jacobian matrix of the $l$-th layer at input $x$,
and $D_l(x)$ is the $n_l \times n_l$ diagonal matrix
with entries $\phi'(z_{l,i}(x))$.
This dependence on $x$ does not complicate the analysis below;
and we write $J_l$ and $D_l$ when the input is clear.

Some of our results concern layers that
squeeze some input directions, i.e.,
$W_l$ has only $r_l < n_{l-1}$ significant singular values
$s_1 \ge \dots \ge s_{r_l}$,
and the remaining ones are negligible.
We call $r_l$ the effective rank of $W_l$.
Such layers are ubiquitous in DNN where compression occurs,
e.g. in bottleneck layers where $n_l < n_{l-1}$,
it is automatically of effective rank $r_l \leq n_l < n_{l-1}$.
For general architecture,
weight matrices of trained networks are often
effectively low-rank \citep{Galanti2022}.

Consider a random perturbation of the weights of
the $l$-th layer,
$W_l \leftarrow W_l + \xi_l$, where
$\xi_l \in \mathbb R^{n_l \times n_{l-1}}$ is
drawn from a zero-mean distribution $P_l$.
We study how $P_l$
affects the layer's behavior.
In particular, when the entries of $\xi_l$ are
\begin{equation}
[\xi_l]_{ij} \sim \mathcal N(0, \sigma^2),
\quad \text{i.i.d. for all } i,j.
\label{eq:isotropic_noise_distribution}
\end{equation}
The perturbation has no preferred direction,
and we denote the distribution by $P_l^{\mathrm{iso}}$.
In SGD, the perturbation arises from
the random draw of a minibatch $\mathcal B$.
Let $g_l(p)$ be the gradient of the loss on example $p$
with respect to $W_l$.
At fixed weights, one update with learning rate $\eta$
perturbs $W_l$ by
\begin{equation}
\xi_l = -\eta \Big(
\frac{1}{|\mathcal B|} \sum_{p \in \mathcal B} g_l(p)
- \mathbb E_p [ g_l(p) ] \Big) ,
\label{eq:minibatch_noise_distribution}
\end{equation}
where $\mathbb E_p$ is over the training examples.
We denote the distribution of this $\xi_l$
by $P_{l;\theta}^{\mathrm{mb}}$.
Note that $P_{l;\theta}^{\mathrm{mb}}$
depends on the current model parameters
$\theta$.
With the minibatch noise of all layers,
$\{\xi_l\}_l$, the update of the model
parameters with learning rate $\eta$ is modeled by the SDE
\citep{Jastrzebski2018}
\begin{equation}
d\theta = -\nabla_\theta L(\theta) dt
+ \sqrt{\frac{\eta}{|\mathcal B|}} C(\theta)^{1/2} dB ,
\label{eq:sgd_minibatch_sde}
\end{equation}
where $C(\theta)$ is the covariance
of the gradient $\{g_l(p)\}_l$ (concatenated as one
vector) over the training examples $p$.
Compared to the isotropic model
\eqref{eq:sgd_brownian},
\eqref{eq:sgd_minibatch_sde}
accounts for the structured (non-isotropic) noise arising from minibatch
sampling.

In the subsections,
we first
analyze the effect of the noise distribution
(the nature of the perturbation)
on the measure $A_l$ of a layer.
Second, we study the effect at
the steady state of training. And
the analysis reveals
an interesting balance
between the gradient noise
pulling away
and the mean gradient
returning to the local minimum.
Third, we study how the perturbation
couples different layers.

\subsection{Layer Gain under Weight Perturbation}
Given a layer $l$ with weight matrix $W_l$,
its Jacobian $J_l(x)$ at an input $x$
characterizes how the layer transforms infinitesimal
input volumes at $x$:
the layer scales volumes by the factor
$\det(J_l J_l^\top)^{1/2}$.
Define the {\em gain} of the layer as
the average log amplification
\begin{align}
A_l &= \mathbb E_{X} \Big[ \frac{1}{2 n_l}
\log \det \big( J_l J_l^\top \big) \Big]
\label{eq:average_log_amplification}
\\
&=
\underbrace{\frac{1}{n_l} \sum_{i \le n_l}
\log s_i(W_l)}_{S_l}
+
\mathbb E_{X} \Big[
    \frac{1}{n_l} \sum_{k \le n_l}
    \log \phi'(z_{l,k}(x)) \Big] ,
\label{eq:gain_two_parts}
\end{align}
where the expectation $\mathbb E_X[\cdot]$
is over the input data and $n_l$
is the output dimension of the layer.
The gain is decomposed into two parts
as in \eqref{eq:gain_two_parts}, where
the Jacobian is decomposed as
$J_l = D_l W_l$,
where $D_l
=\textrm{diag}[\phi'(z_{l,1}(x)),
\dots, \phi'(z_{l,n_l}(x))]
$.
Here $s_1(W_l) \ge s_2(W_l) \ge \dots$
are the singular values of $W_l$.
The first term $S_l$ is a function of
the layer weights $W_l$ and is moved
outside the expectation.
Most of the results below also hold for $S_l$ alone,
which remains well-defined for architectures such as ReLU networks,
where $\log \phi'$ is not.
Therefore, $S_l$
is meaningful for characterizing
a layer; it is referred to as {\em weight amplification}
and used in our experiments on real-sized networks.
When $W_l$ is not full rank,
which is common in trained networks,
$\det(J_l J_l^\top)$ is ill-behaved,
we would measure the
output volume only along
the directions
of the effective rank $r_l$.

We are mainly interested in the study of
$A_l$ responding to perturbations of the weights
during training.
As in \eqref{eq:layer_jacobian},
$A_l$ directly depends on $W_l$.
It is worth noting that
$A_l$ also depends on the other layers of the network,
through the chain of {\tt input data~$x_0$} $\rightarrow$
{\tt preceding layers} $\rightarrow$
{\tt layer input~$x_{l-1}$} $\rightarrow$
{\tt activation derivatives $D_l$}.
We will slightly abuse notation and use
$A_l(W_l)$ when focusing on perturbations
of layer $l$,
and $A_l(\theta)$ when considering
the training dynamics of the network.

\begin{theorem}
\label{thm:alignment}
Let $W_l$ have rank $n_l$.
Let $\phi' > 0$, let $\log \phi'$ grow at most polynomially,
and let $\log \phi'$ be twice continuously differentiable
in a neighborhood of every $z_{l,k}(x)$, with
\begin{equation}
\kappa(z) = - \tfrac{1}{2} (\log \phi')''(z) \ge 0 .
\end{equation}
Fix $\theta$ and perturb only $W_l$.
\begin{enumerate}
\item Let $x_{l-1}$ lie in the row space of $W_l$
for every input $x$.
If $\xi_l \ne 0$ and $\xi_l u = 0$
for every $u$ in the row space of $W_l$,
then $A_l(W_l + \xi_l) > A_l(W_l)$.
\item Let $\xi_l = \sigma \zeta$,
where $\zeta$ is a random matrix with zero mean
and finite moments.
If $\zeta v = 0$ for every $v$ with $W_l v = 0$,
and $\mathbb E[ \mathrm{tr}( (W_l^{+} \zeta)^2 ) ] > 0$,
where $W_l^{+}$ is the pseudoinverse of $W_l$,
then $\mathbb E[ A_l(W_l + \xi_l) ] < A_l(W_l)$
for all sufficiently small $\sigma > 0$.
\end{enumerate}
\end{theorem}
\begin{center}
\includegraphics[width=.7\columnwidth]{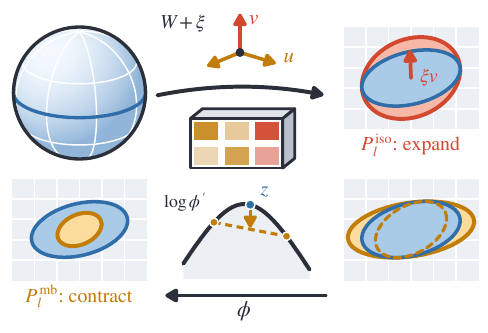}
\end{center}
The theorem~\ref{thm:alignment} compares
average effects of the perturbation on $W_l$
in two kinds of directions.
The figure is an intuitive illustration of the idea:
When there is input directions
that are squashed by $W_l$ (e.g. the null space
when rank $W_l < n_{l-1}$),
noises in these directions
expands the image (red).
Noise on a direction $u$ in the row space of $W_l$
can expand or contract the image,
but the log volume decreases on average.
The activation $\phi$ decreases it further (yellow).
The following corollaries
prescribe the effects of isotropic and minibatch noises:
Isotropic noise acts on both kinds of directions,
while minibatch noise falls in the input space spanned by
the previous layer $x_{l-1}$.
This is because the gradient of a single example $p$
has the form $g_l(p) = \delta_p x_{l-1}(p)^\top$,
where $\delta_p$ is the gradient of the loss
with respect to $z_l$.
\begin{corollary}
\label{cor:minibatch}
Let $W_l$ and $\phi$ be as in Theorem~\ref{thm:alignment}.
If $\mathbb E_p[g_l(p)] = 0$,
$x_{l-1}$ lies in the row space of $W_l$
for every training example,
and $\mathrm{tr}(W_l^{+} g_l(p)) \ne 0$
for at least one training example $p$,
then
$\mathbb E_{\xi_l \sim P_l^{\mathrm{mb}}}
[ A_l(W_l + \xi_l) ] < A_l(W_l)$
for all sufficiently small $\eta > 0$.
\end{corollary}
\begin{corollary}
\label{cor:isotropic}
Let $\phi$ be as in Theorem~\ref{thm:alignment},
and let $W_l$ have rank $r_l \ge 1$
with nonzero singular values $s_1, \dots, s_{r_l}$.
If
\begin{align}
& \frac{n_{l-1} + n_l - 2 r_l - 1}{2 r_l}
\sum_{i \le r_l} \frac{1}{s_i^2}  \nonumber \\
& > \mathbb E_x \Big[ \| x_{l-1} \|^2
\frac{1}{n_l} \sum_{k \le n_l} \kappa(z_{l,k}(x)) \Big] ,
\label{eq:iso_condition}
\end{align}
then
$\mathbb E_{\xi_l \sim P_l^{\mathrm{iso}}}
[ A_l(W_l + \xi_l) ] > A_l(W_l)$
for all sufficiently small $\sigma > 0$.
When $r_l = n_l$, the left side of \eqref{eq:iso_condition} is
$\frac{n_{l-1} - n_l - 1}{2 n_l} \mathrm{tr} \big( (W_l W_l^\top)^{-1} \big)$.
\end{corollary}

\subsection{Steady State}

In SGD training, the weights keep varying indefinitely
due to the minibatch noise;
however, the distribution of the weights
can reach a steady state.
Let $\rho(\theta, t)$ be the density of $\theta$
at time $t$ under \eqref{eq:sgd_minibatch_sde}.
The time evolution of $\rho$ is described by
the Fokker--Planck equation
\citep{Risken1996, Chaudhari2018},
\begin{equation}
\partial_t \rho
= \nabla_\theta \cdot \big( \rho \nabla_\theta L \big)
+ \frac{\eta}{2 |\mathcal B|}
\sum_{i,j} \partial_i \partial_j \big( C_{ij} \rho \big) ,
\label{eq:density_evolution}
\end{equation}
where $i, j$ run over the entries of $\theta$.
The first term on the r.h.s. is the drift,
corresponding to the full  gradient $\nabla_\theta L$,
where $L$ is the full training loss.
The second term is the diffusion
due to the minibatch noise.
At \emph{steady state} the time derivative vanishes.
Denote the distribution by $\pi_\eta$ (note
the dependency on the learning rate $\eta$).
In particular, the average of $A_l$ over the weights,
$\int A_l \pi_\eta d\theta$, does not change with time.
Multiplying \eqref{eq:density_evolution} by $A_l$
and integrating by parts gives
\begin{equation}
\mathbb E_{\pi_\eta} \big[ \langle \nabla A_l, \nabla L \rangle \big]
= \frac{\eta}{2 |\mathcal B|}
\mathbb E_{\pi_\eta} \big[ \mathrm{tr}( C \nabla^2 A_l ) \big] ,
\label{eq:steady_rate}
\end{equation}
where $\nabla A_l$ and $\nabla^2 A_l$ are
the 1st and 2nd derivatives of $A_l$ w.r.t. $\theta$.
The drift moves the weights toward a minimum of $L$,
and changes the average of $A_l$ at the rate
$- \mathbb E_{\pi_\eta}
[ \langle \nabla A_l, \nabla L \rangle ]$.
The diffusion moves the weights away from the minimum,
and changes the average of $A_l$ at the rate on the r.h.s.
At steady state the two balance each other.
For a small learning rate, the weights stay close to
a minimum $\theta^*$ of $L$.
Near $\theta^*$ the drift is approximately linear,
$\nabla L(\theta) \approx H (\theta - \theta^*)$,
where $H$ is the Hessian of $L$ at $\theta^*$,
and the diffusion is approximately constant,
$C(\theta) \approx C(\theta^*)$.
The steady state is then determined by $H$ and $C(\theta^*)$,
for which we have the following relation.
Recall from \eqref{eq:sgd_minibatch_sde} that $C(\theta)$
is the covariance of the gradients
over the training examples.

\begin{theorem}
\label{thm:steady_hessian}
Let $\theta^*$ be a minimum of $L$ whose Hessian
$H = \nabla^2 L(\theta^*)$ is positive definite.
Let $S$ be the solution of
\begin{equation}
H S + S H = C(\theta^*) ,
\label{eq:lyapunov}
\end{equation}
and let $b = \nabla_\theta \mathrm{tr}( \nabla^2 L(\theta) S )$
at $\theta^*$.
Let $\pi_\eta$ be steady states of \eqref{eq:sgd_minibatch_sde}
for which \eqref{eq:steady_rate} holds
(%
the function of interest, $A_l$, can also be
    $\theta_i-\theta^*_i$ and
    $(\theta_i-\theta^*_i)(\theta_j-\theta^*_j)$%
).
Assume that
$\mathbb E_{\pi_\eta} \| \theta - \theta^* \|^3 = o(\eta)$
as $\eta \to 0$.
And let the derivatives of $L$, $A_l$ and $C$
be bounded on the supports of $\pi_\eta$
up to appropriate orders (4 for $L$, 3 for $A_l$, 1 for $C$).
Then, as $\eta \to 0$,
\begin{align}
&\mathbb E_{\pi_\eta}[A_l(\theta)] - A_l(\theta^*) \nonumber \\
= &\frac{\eta}{2 |\mathcal B|}
\Big( \mathrm{tr}( \nabla^2 A_l S )
- \langle \nabla A_l, H^{-1} b \rangle \Big) + o(\eta) ,
\label{eq:steady_A}
\end{align}
where the derivatives of $A_l$ are taken at $\theta^*$.
\end{theorem}
In the steady state, weight variance is
\begin{equation}
\mathrm{Cov}_{\pi_\eta}(\theta)
= \frac{\eta}{|\mathcal B|} S + o(\eta) .
\label{eq:steady_cov}
\end{equation}
Because $A_l$ is not a linear function of $\theta$,
its average over this spread differs from its value at the mean
by $\frac{1}{2} \mathrm{tr}( \nabla^2 A_l \mathrm{Cov}_{\pi_\eta}(\theta) )$.
This is the term
$\frac{\eta}{2 |\mathcal B|} \mathrm{tr}( \nabla^2 A_l S )$
in \eqref{eq:steady_A}.
The mean of the weights is not $\theta^*$:
\begin{equation}
\mathbb E_{\pi_\eta}[\theta] - \theta^*
= - \frac{\eta}{2 |\mathcal B|} H^{-1} b + o(\eta) .
\label{eq:steady_mean}
\end{equation}
Moving from $\theta^*$ to this mean changes $A_l$ by
$\langle \nabla A_l, \mathbb E_{\pi_\eta}[\theta] - \theta^* \rangle$.
This is the term
$- \frac{\eta}{2 |\mathcal B|} \langle \nabla A_l, H^{-1} b \rangle$
in \eqref{eq:steady_A}.
In the eigenbasis of $H$, with eigenvalues $\lambda_i$,
the solution of \eqref{eq:lyapunov} is
$S_{ij} = C_{ij}(\theta^*) / (\lambda_i + \lambda_j)$.%
\footnote{Let $u_i$ be orthonormal eigenvectors of $H$,
$H u_i = \lambda_i u_i$.
Multiplying \eqref{eq:lyapunov} by $u_i^\top$ from the left
and by $u_j$ from the right gives
$u_i^\top H S u_j + u_i^\top S H u_j
= (\lambda_i + \lambda_j) u_i^\top S u_j
= u_i^\top C(\theta^*) u_j$,
where $S_{ij} = u_i^\top S u_j$
and $C_{ij} = u_i^\top C u_j$.
Multiplying \eqref{eq:steady_mean} by $u_i^\top$ gives
$u_i^\top ( \mathbb E_{\pi_\eta}[\theta] - \theta^* )
= - \frac{\eta}{2 |\mathcal B|} u_i^\top b / \lambda_i + o(\eta)$.}
Both $S$ and $H^{-1} b$ therefore weight the noise $C$
by the inverse of the eigenvalues of $H$:
the directions in which the loss is flat
contribute most to the change of $A_l$.

The minibatch noise spreads the weights around $\theta^*$,
and the gradient pulls them back.
If the loss were quadratic,
this pull would be equally strong
at equal distances on the two sides of $\theta^*$,
and the average position of the weights would be $\theta^*$.
In a neural network, the curvature of the loss
changes with the weights,
so the pull is weaker on the side
where the curvature is smaller.
The average position of the weights
therefore shifts to that side \eqref{eq:steady_mean}.
In a direction where the loss is flat,
the gradient grows slowly with the distance from $\theta^*$,
so the weights shift further
before the gradient balances the effect of the noise.
At the shifted position,
$A_l$ has a different value from $A_l(\theta^*)$.

\subsection{Multiple Layer Coupling through
Gradient Noises}
\label{sec:coupling}

The steady  state analysis applies for a system
for which the only source of forcing is the
perturbation of its weights through the
gradient noise. I.e. the input-output
relation that the system is set to follow
is fixed, and the perturbations
are making the loss and gradients fluctuate
around a fixed point
(``minibatch-quantities'' vs
their full-batch version).
In a multilayer network, however,
layer $l$ interacts with the other layers:
$W_l$ determines the inputs of the later layers,
and the gradients of the earlier layers.
Therefore the minibatch noise in one layer can
propagate its effects
to other layers;
and the steady state
of the entire network
has a more complicated
dynamic structure:
the gains of different layers
can turn around each other in cycles
(layerwise perspective of the circulation in
\citep{Chaudhari2018}).

Consider two layers $p$ and $q$.
When their gains turn around each other,
the trajectory of $(A_p, A_q)$ sweeps an area.
We consider this area after the
entire network training
has reached the steady state.

We measure the circulation of layers $p$ and $q$
by the average signed area
that the point $(A_p(\theta_t), A_q(\theta_t))$
sweeps per unit time.
In particular, define
\begin{equation}
    \omega_{pq} = \frac{1}{2T} \mathbb E
    \int_0^T \big( A_p \, dA_q - A_q \, dA_p \big) ,
    \qquad \theta_0 \sim \pi_\eta ,
\label{eq:area_rate}
\end{equation}
where $\theta_t$ follows
\eqref{eq:sgd_minibatch_sde}
and one step of SGD corresponds
to $\eta$ units of $t$.
Note that if all the layers evolve in a synchronized manner,
the point moves back and forth along a line
for every pair $(p, q)$,
and sweeps no area.
Hence $\omega_{pq}$
measures how fast, and in which direction,
the gains of layers $p$ and $q$ turn around each other.
When the layers are coupled by
internal mechanisms, such as one layer affecting
the inputs or gradients of the other,
one layer can change consistently ahead of the other,
resulting in a circulation in the $(A_p, A_q)$ plane.

\begin{theorem}
\label{thm:rotation}
Under the assumptions of Theorem~\ref{thm:steady_hessian}, let
\begin{equation}
Q = \frac{\eta}{2 |\mathcal B|} ( H S - S H ) .
\label{eq:rotation_Q}
\end{equation}
Then
\begin{enumerate}
\item[(a)] $\omega_{pq} = \langle \nabla A_p , Q \nabla A_q \rangle + o(\eta)$,
where the derivatives are taken at $\theta^*$;
\item[(b)] $Q$ is the unique solution of
$H Q + Q H = \frac{\eta}{2 |\mathcal B|}
\big( H C(\theta^*) - C(\theta^*) H \big)$,
so $Q = 0$ if and only if $H C(\theta^*) = C(\theta^*) H$.
\end{enumerate}
\end{theorem}
The proof is in Appendix~\ref{app:rotation_proof}.
The antisymmetric matrix $Q$ is the part of the dynamics
that rotates the weights in the steady state
\citep{Kwon2005},
and its relation to the area enclosed in a plane
is known for linear diffusions
\citep{Ghanta2017, Gonzalez2019}.
Theorem~\ref{thm:rotation}
demonstrates a rotational relationship
between
layer characteristics $A_p$ and $A_q$
in a random process.

By (b), the layers generally turn around each other
at the order $\eta / |\mathcal B|$
when the noise covariance and the Hessian
do not share eigenvectors (thus do not commute).
The isotropic noise of \eqref{eq:sgd_brownian}
has a covariance proportional to the identity,
so it gives $\omega_{pq} = 0$ for every pair of layers.
It is conventional to
hypothesize that the noise
covariance is aligned with the Hessian
\citep{Zhu2019, Xie2021, Kunin2023}.
If the noise has such covariance structure,
$Q$ vanishes and the rotational effect
disappears.
In experiments, we show that
observed dynamics of deep networks
often
demonstrate rotations.
More specifically,
in a DNN, a change of $W_p$
changes the inputs of the later layers
and the gradients that reach the earlier layers,
so the block of $H$ between the weights of layers $p$ and $q$
is generally non-zero.
Similarly,
off-diagonal blocks of gradient covariance $C(\theta^*)$
are generally non-zero as well.
Moreover, the $C$ and $H$ are often not proportional
to each other, due to the network
usually deviating from $\theta^*$ and
the residuals of individual samples
make the construction of the two matrices different.
See Appendix~\ref{app:noise_curvature} for more details.

Inheriting the condition of
Theorem~\ref{thm:steady_hessian}
in
Theorem~\ref{thm:rotation}
makes the development
straightforward, and it
allows us to
derive more details about the rotation.
However, in practice, training whole networks
to reach a steady state is often
difficult.
The core mechanism in Theorem~\ref{thm:rotation}
leading to
rotation
can still hold even if the network
is off the steady state.
Near a critical point $\theta_c$ of $L$
with Hessian $H_c$, not necessarily a minimum,
let $P_t$ be the second moment of $\theta_t - \theta_c$
under the linearized dynamics.
The mean rate of signed area at time $t$ is then
$\frac{1}{2} \big\langle \nabla A_p ,
( H_c P_t - P_t H_c ) \nabla A_q \big\rangle$
(Appendix~\ref{app:rotation_proof}).
This covers the relaxation of the layers
after a large perturbation of the weights.
The same quantity is measured by the time-lagged covariance
$R_{pq}(\tau) = \mathrm{Cov}\big(A_p(\theta_t), A_q(\theta_{t+\tau})\big)$:
for a steady state of a diffusion,
$\omega_{pq} = \frac{1}{2} \frac{d}{d\tau}
\big( R_{pq}(\tau) - R_{qp}(\tau) \big) \big|_{\tau = 0}$
\citep{Gonzalez2019}.
So $\omega_{pq} > 0$ when the value of $A_p$ now
is more similar to the value of $A_q$ a moment later
than the other way round.
Fig.~\ref{fig:coupled_layers} shows the turning of the layers
in three networks.

\section{Experiments}

The theoretical analysis is observed
in experiments on
both synthetic and practical
neural network models and data sets.
In all experiments
except for the first single-layer setting
(see below),
the weights are initialized
with elements drawn independently from
Gaussian distribution, with normalized
variance
$\mathcal N(0, n^{-1}_{l-1} \sigma^2)$.
$n_{l-1}$ is the number of inputs
of $l$-th layer.
We use the $\mathrm{tanh}$ activation as
a standard choice satisfying
the conditions in Theorem~\ref{thm:alignment}.
Due to its high relevance to the
practical applications, $\mathrm{ReLU}$
is also tested in most experiments.
We have found the results
are usually consistent between the
two activations.

We first examine
the effect of different types of disturbances (noisy
gradients) as discussed in Theorem~\ref{thm:alignment}
and Corollaries~\ref{cor:minibatch} and~\ref{cor:isotropic}
on a single layer.
The numerical test is conducted on
a weight matrix $W \in \mathbb R^{4 \times 10}$ with rank $r = 4$,
under both activations.
The weight matrix is constructed
using random singular vectors with elements
drawn independently from the standard Gaussian.
$
W = Q(G) \mathrm{diag}(s_1, \dots, s_r) Q(G')^\top ,
$
where the elements of $G \in \mathbb R^{4 \times r}$
and $G' \in \mathbb R^{10 \times r}$
are drawn independently from $\mathcal N(0, 1)$,
and $Q(G)$ is the Q-matrix with orthonormal columns
in the QR decomposition of $G$.
The singular values $s_1, \dots, s_4$ are
equally spaced between $1.6$ and $0.8$.

The task is a single-layer teacher--student regression,
$\min_W \sum_p \| \phi(W x_p) - y_p \|^2$.
The targets $y_p = \phi(W x_p) + e_p$ are constructed so that
the given $W$ is a critical point.
This case studies the difference between
the minibatch noise perturbation and the Brownian motion
near a critical point.
The data set has $60$ examples from the teacher
network.
A few input distributions are considered.
The inputs distribution is constructed from
a multivariate Gaussian
in $\mathbb R^{10}$.
The directions outside the
row space of $W$
is squashed by $c \in [0, 1]$.
At $c = 0$, we have the basic
case where the inputs lie in the row space
\citep{Galanti2022},
as assumed in Corollary~\ref{cor:minibatch}.
The minibatch noise is computed from
minibatches of $4$ examples.
More details on
the task setup is provided in Appendix~\ref{app:single_layer}.

\begin{figure}[t]
\centering
\includegraphics[width=\columnwidth]{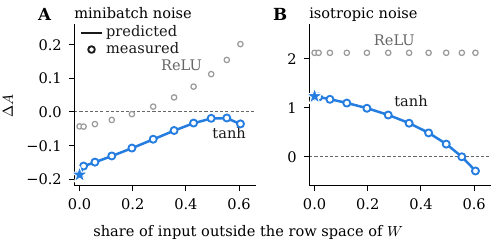}
\caption{
How perturbations in one layer change
the {\em average log amplification}
($A$ in \eqref{eq:average_log_amplification}).
{\bf A}. Minibatch noise
and {\bf B}. Isotropic noise
represent two types of weight perturbations.
The change in $A$ in response to different
input distributions is measured
(broken line at $\Delta A = 0$
indicating no change in average scaling).
Horizontal axis
shows the proportion
of input signals outside the
row space of $W$ (star: condition at
Corollary~\ref{cor:minibatch}).
See text for further explanation.
}
\label{fig:derivation_check}
\end{figure}

\begin{figure*}[t]
\centering
\includegraphics[width=\textwidth]{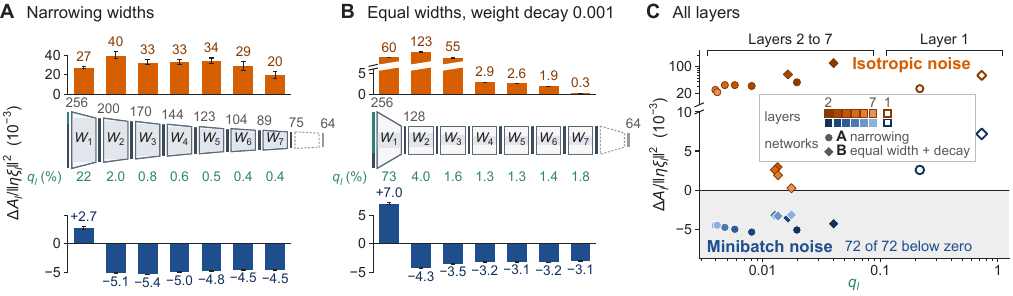}
\caption{Change of $A_l$ in multi-layer networks in SGD.
{\bf A}. Network with narrowing widths.
{\bf B}. Network with equal widths and weight decay $0.001$.
The changes of layerwise $A_l$ due to minibatch noise (blue, bottom)
and isotropic noise (orange, top) are shown against the layers.
Bars: mean over the measured steps after $3 \times 10^4$;
whiskers: smallest to largest value.
Measurements are normalized by the squared
Frobenius norm of the perturbation.
$q_l$: share of the squared norm of the input to layer
$l$ {\em outside} the row space of $W_l$.
The effective ranks of the layers are indicated
by the shades in the architecture diagram.
{\bf C}.
Summary of the normalized change of $A_l$.
}
\label{fig:trained_layers}
\end{figure*}

Fig.~\ref{fig:derivation_check} shows the
average change of
the layer's average
log amplification
when it is applied to different
input distributions
(Recall that in \eqref{eq:average_log_amplification},
$A$ is defined by taking expectation over the
input volume.)
We tested two types of weight perturbations:
i) the noise from the gradient of a minibatch of $4$ samples
(see Appendix~\ref{app:single_layer} for the construction),
and ii) the isotropic noise.
Panel A and B show that
the perturbed layer shrinks or expands
the input volume
as expected by the theory.
The stars mark the inputs lying in the
row space of $W$,
which is the common case in a network fit to data
and the condition of Corollary~\ref{cor:minibatch}.
The other input distributions test how
far the shrink or expansion
tolerates inputs outside the row space.
For $\tanh$, both effects keep their signs
until about half of the input energy
lies outside the row space.
The theoretical analysis (solid lines)
agrees with the observed behavior (circles).
E.g. for $\tanh$, the minibatch noise still lowers $A$
(Corollary~\ref{cor:minibatch})
when $60\%$ of the input energy
lies outside the row space.
When the conditions
of the activation function
are not strictly satisfied,
e.g. the $\mathrm{ReLU}$,
the observed shrink or expansion
is still as expected.

\begin{figure*}[t]
\centering
\includegraphics[width=\textwidth]{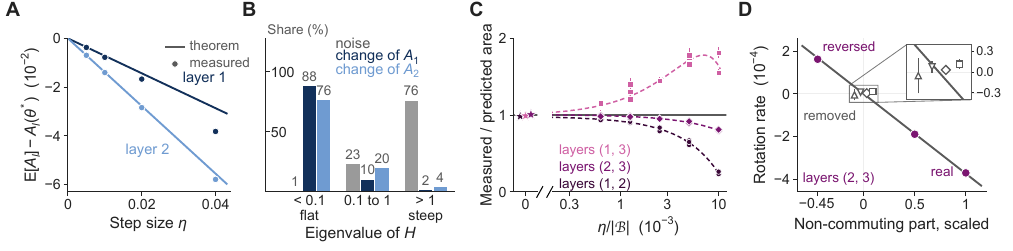}
\caption{Steady state of a small network.
(A) $\mathbb E_{\pi_\eta}[A_l(\theta)] - A_l(\theta^*)$
against the step size $\eta$.
(B) Shares of the variance of the gradient noise (grey)
and of the predicted change of $A_l$ (blue)
along the eigenvectors of $H$,
grouped by eigenvalue.
(C)
Rate of area sweep by $(A_p, A_q)$ at different
SGD noise strengths $\eta / |\mathcal B|$ (logarithmic axis).
The plotted marks represent
measured rates divided by
predictions by Theorem~\ref{thm:rotation}(a).
Broken-line curves
are fit to the measured rates.
The stars indicate the extrapolated values
at $\eta / |\mathcal B| = 0$.
(D) Rotation rate of layers $(2, 3)$
in response to
the manipulated non-commuting
part of the noise (horizontal axis).
The rotation rate scales linearly
with the strength of the non-commuting
part. When the noise covariance
commutes with $H$,
the rotation rate vanishes.
(See text for details.)
}
\label{fig:steady_small_net}
\end{figure*}

We next examine Theorem~\ref{thm:alignment}
in more practical settings.
Two networks of 8 fully connected $\tanh$
layers are trained by SGD for at least $10^6$ steps%
\footnote{
All observed quantities in this experiment
varied little after $10^4 \sim 10^5$ steps.
See Appendix~\ref{app:trained_layers} for details.
}.
The layers in both networks
have (effective) ranks lower than the
input dimensions. This is either
by design in a narrowing network architecture,
or due to an emergent low-rank structure during
training \citep{Galanti2022}.
The architectures are illustrated in
Fig.~\ref{fig:trained_layers}.
As SGD has saturated,
the effect of minibatch noise
on a single layer is equivalent to
fixing the other layers and
applying the minibatch gradient
on the layer being tested.
The isotropic noise is sampled as a Gaussian
matrix.
The change of scaling of the layers
agrees well with Theorem~\ref{thm:alignment},
i.e. minibatch gradients turn a layer shrinking
and isotropic noise expanding.
A single exception is the first layer,
which receives the raw inputs.
The raw inputs
are isotropic in the data space of $256$
dimensions,
so a large share of them lies outside the row space of $W_1$
($q_1 = 22\%$ and $73\%$).
There the minibatch noise expands the layer.

To check the
steady state analysis in
Theorem~\ref{thm:steady_hessian},
a small 3-layer network is trained
to a critical point $\theta^*$.
The Hessian, and the noise covariance $C$,
and the solution $S$ of \eqref{eq:lyapunov}
are computed at $\theta^*$.
From this point, SGD is run, and
snapshots of the system
and gradients of individual samples are
collected.
Hence we are checking
the steady state of a dynamics system as stated in
Theorem~\ref{thm:steady_hessian},
rather than the static properties at
the critical point.
Note that the minibatch gradients are considered
as noises at $\theta^*$, and we
do not study the isotropic noises
in this experiment.
(See
Appendix~\ref{app:steady_small_net} for
details.)

In Fig.~\ref{fig:steady_small_net},
Panel A shows the difference between the
average of $A_l$ over this steady state
and its value {\em at the minimum},
$\mathbb E_{\pi_\eta}[A_l(\theta)] - A_l(\theta^*)$.
The differences are computed at 4
learning rates $\eta$.
The noise spreads the weights around $\theta^*$,
and their average position shifts to the side
where the loss is flatter
and the pull of the gradient is weaker.
A larger $\eta$ makes the noise stronger,
so the weights spread and shift further.
It is expected that the difference grows with $\eta$.
The figure compares the measured differences (dots)
with the values predicted by Theorem~\ref{thm:steady_hessian}
(lines).
The theory works as expected:
the error decreases with small $\eta$, as
expected from vanishing higher-order terms.

Panel B analyzes the gradient noise
and the change of $A_l$ along
the eigen-directions of the Hessian $H$.
The directions are grouped by their eigenvalues.
The figure shows three groups of directions:
``flat'': eigenvalues $<0.1$,
``intermediate'': eigenvalues between $0.1$ and $1$,
``steep'': eigenvalues $>1$, based on their eigenvalues.
A trend is observed that
the gradient
noise lies mostly along the steep directions,
while $A_l$ changes mostly along the flat ones.
Hence after a perturbation,
$\{A_l\}$ of the layers recover
slower than the weights.
When the rates are systematically different
between the layers, e.g. layer $p$ and $q$,
a circulating pattern can emerge between
$(A_p, A_q)$.

The observation of the slow recovery of $\{A_l\}$
has motivated the study of coupled layer dynamics
as in Theorem~\ref{thm:rotation}. We
characterize the circulation
in terms of
the rate $\omega_{pq}$ at which the point $(A_p, A_q)$
sweeps a signed area \eqref{eq:area_rate}.
In this small network we can compute
$H$, $C$ and $S$ at $\theta^*$,
and compare the rate predicted by
Theorem~\ref{thm:rotation}(a)
with the SGD simulation.
Panel C of Fig.~\ref{fig:steady_small_net}
shows the comparison between the predicted rate and the
rate observed in the SGD simulation at
different values of $\eta / |\mathcal B|$,
the ratio of the learning rate to the batch size,
which sets the size of the noise of SGD
\citep{Jastrzebski2018}.
As $\eta / |\mathcal B| \to 0$,
the ratio of the measured rate to the predicted one
approaches $1$ for all three pairs of layers.

We also perform
counterfactual experiments
by
replacing the noise by imposing specific
structures on the noise covariance $C$.
This is to test
Theorem~\ref{thm:rotation}(b).
The tests show that
the rotation comes from the part of the noise
that does not commute with $H$.
Panel D shows the result for layers $2$ and $3$.
We keep the trace of the noise covariance,
and scale the part of $C$ that does not commute with $H$
by different factors (the horizontal axis):
the factor $1$ is the real minibatch noise,
$0$ removes the non-commuting part,
and $-0.45$ reverses it.
The measured rate follows the prediction
of Theorem~\ref{thm:rotation} (line) in all cases.
It vanishes when the non-commuting part is removed.
It also vanishes for three other
covariances that commute with $H$
(open markers).
The rotation changes sign when the
non-commuting part is reversed.
The measured rates agree well with the predicted ones
in all settings.

\renewcommand{\dbltopfraction}{0.9}
\renewcommand{\textfraction}{0.1}

\begin{figure*}[t]
\centering
\includegraphics[width=\textwidth]{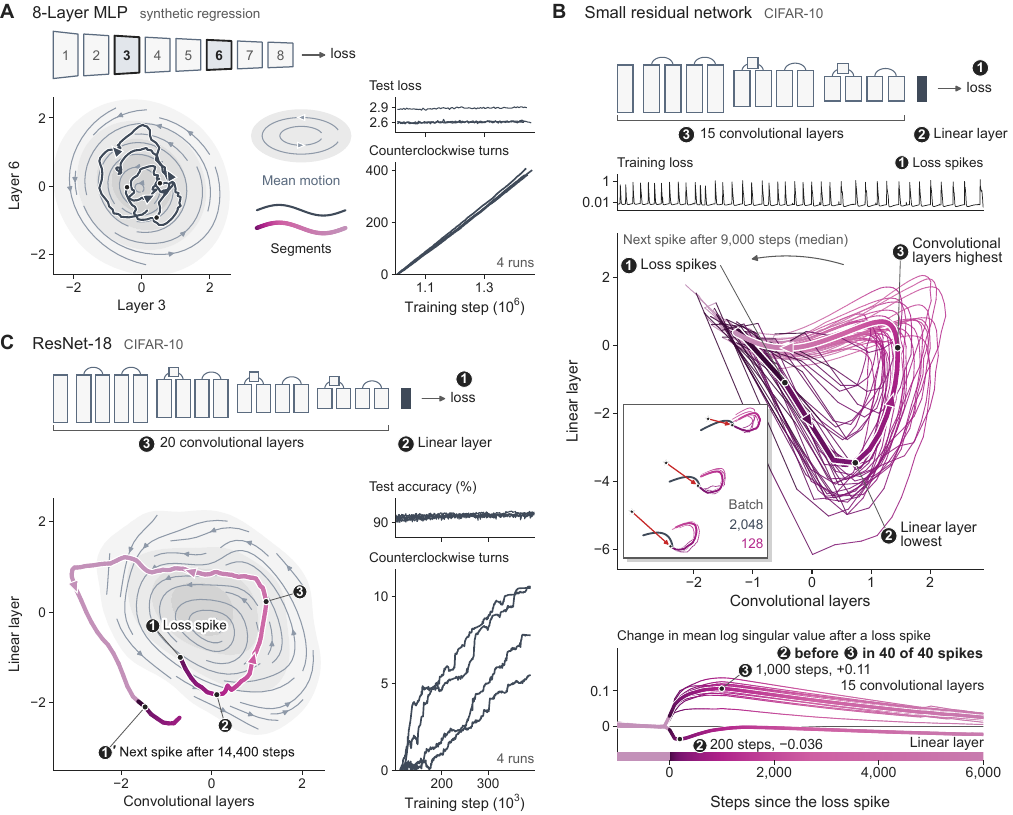}
\caption{
Coupled dynamics of layer amplification in DNNs under SGD.
Axes of the flow and trajectory plots show
the weight amplification of the named layer, or group of layers
(see text for details).
{\bf A}: two layers in the 8-layer synthetic network (see Fig.~\ref{fig:trained_layers}A);
{\bf B (small), C (ResNet-18)}: convolutional vs linear layers
in CIFAR-10 classification.
{\bf A}~and~{\bf C} show the mean velocity field
of the coupled amplification between layers,
along with sample segments
of the trajectories.
Right panels show the test loss (A) or test accuracy (C), and
the signed area swept by the runs divided by $2\pi$.
{\bf B} records
the training after training accuracy saturates in SGD.
Training loss spikes are observed. Each spike corresponds to
a loop in the trajectory of the layers (center
panel in B).
The inset shows three spikes of
a comparison run:
after each spike (red arrow from the stars),
we record forked trajectories
with an additional batchsize $2{,}048$
(bold black; original batchsize $128$, magenta).
Lower panel records the
change of the mean log amplification of
the linear and convolutional layers after the loss spikes.
}
\label{fig:coupled_layers}
\end{figure*}

Direct computation of the Hessian
and probe meaningful layer-wise interactions
are challenging for most practical deep neural networks.
However,
the mechanism of Theorem~\ref{thm:rotation}
often remains valid.
The noise of SGD is in general not aligned
with the curvature of $H$.
Meaningful coupling between layers
exists and can be
observed as circulation patterns of $(A_p, A_q)$
without explicitly computing $H$.
Fig.~\ref{fig:coupled_layers} shows how
the layers move together in three networks:
an eight-layer network on the synthetic task (Panel A),
a small residual network on CIFAR-10 (Panel B),
and ResNet-18 on CIFAR-10,
with about $1.1 \times 10^7$ parameters (Panel C).
The network in Panel A has no loss spikes.
Its layers $3$ and $6$ keep turning at a nearly constant rate,
with $8.7$ to $9.3$ turns in $10{,}000$ steps
in four runs with different random seeds
(Appendix~\ref{app:layer_pairs}).

The axes of the main 2D plots showing
the circulating layer coupling
are defined as follows.
For a layer $l$, let
$S_l(t) = \frac{1}{n_l} \sum_i \log \sigma_i(W_l(t))$
be the mean log singular value of its weight matrix at step $t$.
We call $S_l$ the weight amplification of layer $l$.
By \eqref{eq:layer_jacobian},
$S_l$ is the part of $A_l$ determined by the weights and independent
of the input data.
It measures how much $W_l$ stretches the input on average.
The axis of a layer is
$x_l(t) = (S_l(t) - \bar S_l(t)) / \mathrm{sd}(S_l - \bar S_l)$,
where $\bar S_l(t)$ is the running mean of $S_l$ centered at $t$.
For an axis of a group of layers (the convolutional block in B and C),
the axis is the mean of $x_l$
over the group, standardized in the same way.
The streamlines of the mean velocity field
in A and C are computed from 4 runs.
We trained these networks for at least $4 \times 10^5$ steps,
until their performance on the test data had saturated\footnote{\interlinepenalty=10000 %
   Panel A used $1.6\times 10^6$ steps,
   Panel B used $5\times 10^5$ steps, and Panel C (ResNet-18)
   used $4\times 10^5$ steps.
   Test evaluation is plotted in A and C; and
   training loss is plotted in B (the behavior
   between training loss spikes is interesting).
}.
The weights, however, keep moving under SGD
\citep{Kunin2023},
so we subtract the running mean of each measured quantity.
The circulation persists over the whole time.

To verify the link between the cyclic behavior
in the dynamics of coupled layers and the noise of SGD,
we conducted a test in the small residual network
on CIFAR-10.
We restarted training from the state right after each
loss spike with different batch sizes.
With batch size $128$, as in the original run,
the circulation is observed
(inset of Fig.~\ref{fig:coupled_layers}B;
the running mean is not subtracted, so the loops drift).
Restarted from the same state with batch size $2{,}048$
and the same learning rate,
the noise of SGD is smaller,
and the circulation mostly disappears.
The loops after the loss spikes
occur away from the steady state,
where the area rate at the end of Section~\ref{sec:coupling} applies.
The details and discussion are in Appendix~\ref{app:spike_batch}.

\section{Discussion}

The insight into how the noise of SGD works
across the layers of a DNN
can also provide new perspectives on
practical applications.
By Corollaries~\ref{cor:minibatch}~and~\ref{cor:isotropic},
the minibatch noise changes $W_l$ in row spaces,
and lowers amplification.
a perturbation in all directions raises it.
A natural development of this idea is that,
as in quantization, rounding the weights
is a perturbation in all directions.
Can the noise of SGD compensate for it?

We test this with a simple experiment.
In the last steps of training,
we round the weights to the target quantization
grid (keeping bits, rounding alone),
continue training with SGD,
and round once more and perform quantization (reduce the bit)
at the end.
Table~\ref{tab:quant_main} shows the result for
ResNet-18 on CIFAR-10.
The procedure of ``pre-quantization'' can be performed
multiple times.
In the experiment, the
quantization is improved
significantly. In some settings, the performance
is close to that of a specialized quantization-aware training
method. The cost of this approach is almost negligible.
(Appendix~\ref{app:quantization} provides more details of the
experiment).

\begin{table}[t]
\centering
\caption{Test error ($\%$) of ResNet-18 on CIFAR-10
after the final rounding, mean over $2$ seeds
(Appendix~\ref{app:quantization}).
Without rounding: $6.05$.}
\label{tab:quant_main}
\small
\begin{tabular}{lccc}
\toprule
Method & $2$ bits & $3$ bits & $4$ bits \\
\midrule
No pre-quantization & $33.29$ & $8.41$ & $6.44$ \\
Rounded once & $16.25$ & $7.34$ & $6.44$ \\
Rounded $10$ times & $9.79$ & $6.89$ & $6.22$ \\
Quantization-aware training & $7.49$ & $6.62$ & $6.49$ \\
\bottomrule
\end{tabular}
\end{table}

The amplification of the layers also gives a way
to watch a network train.
A loss that has stopped improving
does not mean that the network has stopped changing:
the layers in Fig.~\ref{fig:coupled_layers} keep moving
long after the test performance has saturated,
as the weights do in \citet{Kunin2023}.
One intriguing example is grokking
\citep{Power2022}:
a network fits its training set quickly after the training starts,
and generalizes to the test set much later;
and the commonly monitored statistics,
such as the training loss or test accuracy,
do not reveal this ongoing change between the two stages.

\begin{figure}[t]
\centering
\includegraphics[width=\columnwidth]{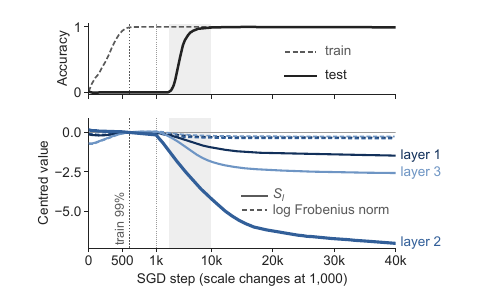}
\caption{Weight amplification during grokking.
Top: training (dashed) and test (solid) accuracy.
Bottom: centred weight amplification $S_l(t) - S_l(t_a)$ of each layer
(solid) and centred log Frobenius norm of $W_l$ (dashed),
where $t_a$ (dotted line) is the step at which the training accuracy reaches
$99\%$.
Grey band: test accuracy rises from $1\%$ to $99\%$.}
\label{fig:grokking_main}
\end{figure}

We tested the present SGD-induced training
dynamics in the context of grokking:
a small 3-layer network (settings are similar to \citet{Power2022},
details in Appendix~\ref{app:grokking})
is trained to learn the
function $(a+b) \bmod 59$.
Fig.~\ref{fig:grokking_main} shows
the weight amplification $S_{1,2,3}(t)$ of the layers ($t$ for training
step)
and the training / test accuracy during the training process.
All $S_l$ have been shifted by an offset
so that at the time
when the training accuracy reaches $99\%$,
the value is 0.
It is observed that the $S_l$ start
to decrease after the network has memorized the training
set.
After a period,
the decrease of layers 1 and 3 speeds up
and at the same time
the test accuracy rises from $1\%$ to $99\%$ (grey band).
So the fast drop of weight amplification
marks the switch from a solution that
memorizes the training set
to one that generalizes.
Note that
over the same period
the Frobenius norms change little (dashed lines).
Once the test accuracy has saturated,
the decrease of $S_l$ slows down again.%

\section{Conclusion}

We have studied how the noise of SGD
changes the gain of each layer of a DNN.
Minibatch noise changes the weights
along the directions spanned by the inputs of a layer,
and it tends to lower the gain of the layer,
while isotropic noise of the same size can raise it.
In the steady state of SGD,
the noise and the mean gradient balance each other,
and the average gain is set by
the covariance of the noise and the Hessian of the loss.
In a DNN, the gains of different layers are coupled,
and they turn around each other in cycles
when the covariance of the noise and the Hessian do not commute,
while the weight distribution remains steady.
Experiments on small models verify the theory,
and the cycles appear in large networks such as ResNet-18
after the common training metrics have saturated.
The gains of the layers can be measured in any trained network,
so the same view can be used to study
other phenomena of training,
as we have done for grokking and quantization.

\bibliography{refs}
\bibliographystyle{icml2026}

\newpage
\appendix
\onecolumn
{
\section{Proof of Theorem~\ref{thm:alignment} and its corollaries}
\label{app:alignment_proof}

\paragraph{Notation.}
Throughout this appendix the layer index $l$ is fixed,
$\theta$ is fixed except for $W_l$,
and we drop the index $l$ where no confusion arises.
We write $n = n_l$, $m = n_{l-1}$, $W = W_l$,
$S = W W^\top$, and $h = \log \phi'$,
so that $\kappa = - \frac{1}{2} h''$.
Because only $W_l$ is perturbed,
the layer input $x_{l-1} = x_{l-1}(x)$ does not change,
and for a perturbed weight matrix $V \in \mathbb R^{n \times m}$
the pre-activation is $z(x) = V x_{l-1}(x)$.
The expectation $\mathbb E_X$ in \eqref{eq:average_log_amplification}
is the average over the finite set of training inputs.
For a matrix $M$, $\| M \|$ is the operator norm,
$\| M \|_F$ is the Frobenius norm,
and $s_{\min}(W) > 0$ is the smallest singular value of $W$,
which is positive because $W$ has rank $n$.
We use the convention $\log 0 = - \infty$.
The pseudoinverse of $W$ is $W^{+} = W^\top S^{-1}$,
so $W W^{+} = I_n$,
and $W^{+} W$ is the orthogonal projection onto the row space of $W$.

\paragraph{Step 1: the two parts of $A_l$.}
Let $V \in \mathbb R^{n \times m}$ and let $D$ be the diagonal matrix
with entries $\phi'(z_k(x))$, where $z(x) = V x_{l-1}(x)$.
Then $J = D V$, and since $D$ and $V V^\top$ are $n \times n$,
\begin{equation}
\det ( J J^\top ) = \det ( D V V^\top D )
= \det(D)^2 \det ( V V^\top ) .
\end{equation}
Since $\phi' > 0$, $\log \det(D)^2 = 2 \sum_{k \le n} h(z_k(x))$.
Dividing by $2n$ and averaging over the inputs gives
\begin{equation}
A_l(V) = A^{W}(V) + A^{\phi}(V) ,
\label{eq:al_two_parts}
\end{equation}
where
\begin{align}
A^{W}(V) &= \frac{1}{2n} \log \det ( V V^\top ) ,
\nonumber \\
A^{\phi}(V) &= \mathbb E_X \Big[ \frac{1}{n} \sum_{k \le n}
h \big( (V x_{l-1})_k \big) \Big] .
\nonumber
\end{align}
The part $A^{W}(V)$ takes values in $[-\infty, \infty)$,
and $A^{\phi}(V)$ is finite because $h$ is finite everywhere.

\paragraph{Step 2: proof of part 1.}
Let $\xi = \xi_l$ satisfy $\xi u = 0$ for every $u$
in the row space of $W$, and $\xi \ne 0$.
For every input, $x_{l-1}$ lies in the row space, so
$(W + \xi) x_{l-1} = W x_{l-1}$,
the pre-activations do not change, and
$A^{\phi}(W + \xi) = A^{\phi}(W)$.
Every column of $W^\top$ lies in the row space of $W$,
so $\xi W^\top = 0$, and transposing gives $W \xi^\top = 0$.
Expanding the product,
\begin{equation}
(W + \xi)(W + \xi)^\top
= S + W \xi^\top + \xi W^\top + \xi \xi^\top
= S + \xi \xi^\top .
\end{equation}
Let $M = S^{-1/2} \xi \xi^\top S^{-1/2}$.
Then $S + \xi \xi^\top = S^{1/2} ( I_n + M ) S^{1/2}$,
and
\begin{equation}
A^{W}(W + \xi) - A^{W}(W)
= \frac{1}{2n} \log \det ( I_n + M )
= \frac{1}{2n} \sum_{i \le n} \log ( 1 + \mu_i ) ,
\end{equation}
where $\mu_1, \dots, \mu_n$ are the eigenvalues of $M$.
The matrix $M$ is symmetric and positive semidefinite, so $\mu_i \ge 0$,
and every term of the sum is nonnegative.
The matrix $M$ is not zero, because
$\mathrm{tr}( \xi \xi^\top ) = \| \xi \|_F^2 > 0$
implies $\xi \xi^\top \ne 0$ and $S^{-1/2}$ is invertible.
So at least one $\mu_i$ is positive, the sum is positive,
and by \eqref{eq:al_two_parts}
$A_l(W + \xi) > A_l(W)$.
This proves part 1.

\paragraph{Step 3: expansion of $h$ in expectation.}
We use the following fact in part 2 and in Corollary~\ref{cor:isotropic}.
Let $z \in \mathbb R$ be one of the values $z_k(x)$,
and let $a$ be a real random variable with $\mathbb E |a|^q < \infty$
for every $q \ge 1$.
Then, as $\sigma \to 0$,
\begin{equation}
\mathbb E [ h(z + \sigma a) ]
= h(z) + \sigma h'(z) \mathbb E[a]
+ \frac{\sigma^2}{2} h''(z) \mathbb E[a^2] + o(\sigma^2) .
\label{eq:al_h_expansion}
\end{equation}
To prove \eqref{eq:al_h_expansion}, let $\delta > 0$ be such that
$h$ is twice continuously differentiable on $[z - \delta, z + \delta]$,
and let $C > 0$ and $p \ge 2$ be such that
$| h(y) | \le C (1 + |y|^p)$ for every $y$,
which exist by the assumption that $\log \phi'$ grows at most polynomially.
Define the remainder
\begin{equation}
\rho(t) = h(z + t) - h(z) - t h'(z) - \frac{t^2}{2} h''(z) .
\end{equation}
For $|t| \le \delta$, Taylor's theorem with the Lagrange remainder gives
$h(z + t) = h(z) + t h'(z) + \frac{t^2}{2} h''(z + \tau t)$
for some $\tau \in (0, 1)$, and so
\begin{equation}
| \rho(t) | \le \frac{t^2}{2} \omega(|t|) ,
\text{ and }
\omega(s) = \max_{|u| \le s} | h''(z + u) - h''(z) | .
\end{equation}
The function $\omega$ is bounded on $[0, \delta]$ by
$2 \max_{|u| \le \delta} | h''(z + u) |$,
and $\omega(s) \to 0$ as $s \to 0$ because $h''$ is continuous at $z$.
For $|t| > \delta$, the growth bound gives
\begin{equation}
| \rho(t) | \le C \big( 1 + 2^p |z|^p + 2^p |t|^p \big)
+ | h(z) | + |t| | h'(z) | + \frac{t^2}{2} | h''(z) | ,
\end{equation}
and since $|t| > \delta$ we have
$1 \le |t|^3 / \delta^3$, $|t| \le |t|^3 / \delta^2$,
$t^2 \le |t|^3 / \delta$ and $|t|^p \le |t|^{p+1} / \delta$.
Hence there is a constant $K$, depending on $z$, $\delta$, $C$, $p$
and $h$ but not on $t$, such that
$| \rho(t) | \le K ( |t|^3 + |t|^{p+1} )$ for $|t| > \delta$.
Combining the two cases with $t = \sigma a$,
\begin{equation}
\mathbb E | \rho(\sigma a) |
\le \frac{\sigma^2}{2}
\mathbb E \big[ a^2 \omega(\sigma |a|) \mathbf 1\{ \sigma |a| \le \delta \} \big]
+ K \big( \sigma^3 \mathbb E |a|^3 + \sigma^{p+1} \mathbb E |a|^{p+1} \big) .
\end{equation}
The random variable inside the first expectation is bounded by
$2 \max_{|u| \le \delta} | h''(z + u) | a^2$,
which is integrable, and it tends to zero for every value of $a$
as $\sigma \to 0$.
By dominated convergence, the first expectation tends to zero,
so the first term is $o(\sigma^2)$.
The second term is $O(\sigma^3)$ because $p + 1 \ge 3$.
So $\mathbb E | \rho(\sigma a) | = o(\sigma^2)$.
Taking the expectation of
$h(z + \sigma a) = h(z) + \sigma a h'(z) + \frac{\sigma^2 a^2}{2} h''(z)
+ \rho(\sigma a)$
gives \eqref{eq:al_h_expansion}.

\paragraph{Step 4: the activation part under a random perturbation.}
Let $\zeta$ be a random matrix with zero mean and finite moments of every order,
and let $\xi = \sigma \zeta$.
For a fixed input, set $a_k = (\zeta x_{l-1})_k$.
Then $\mathbb E[a_k] = 0$,
and $|a_k| \le \| \zeta \|_F \| x_{l-1} \|$,
so $a_k$ has finite moments of every order.
Applying \eqref{eq:al_h_expansion} with $z = z_k(x)$ and $a = a_k$,
using $h'' = - 2 \kappa$,
and averaging over the finitely many inputs and over $k$,
\begin{equation}
\mathbb E [ A^{\phi}(W + \sigma \zeta) ] - A^{\phi}(W)
= - \sigma^2 \mathbb E_X \Big[ \frac{1}{n} \sum_{k \le n}
\mathbb E [ (\zeta x_{l-1})_k^2 ] \kappa(z_k(x)) \Big]
+ o(\sigma^2) .
\label{eq:al_act_part}
\end{equation}
Since $\kappa \ge 0$, the coefficient of $\sigma^2$ is not positive.

\paragraph{Step 5: the weight part when $\zeta$ vanishes on the null space.}
Assume now, as in part 2, that $\zeta v = 0$ for every $v$ with $W v = 0$.
The matrix $I_m - W^{+} W$ is the orthogonal projection onto the null space
of $W$, so $\zeta ( I_m - W^{+} W ) = 0$, that is,
$\zeta = \zeta W^{+} W$.
Let $B = \zeta W^{+} \in \mathbb R^{n \times n}$. Then
\begin{equation}
W + \sigma \zeta = W + \sigma \zeta W^{+} W = ( I_n + \sigma B ) W ,
\end{equation}
and therefore
\begin{align}
\det \big( (W + \sigma \zeta)(W + \sigma \zeta)^\top \big)
&= \det \big( ( I_n + \sigma B ) S ( I_n + \sigma B )^\top \big)
\nonumber \\
&= \det ( I_n + \sigma B )^2 \det S .
\end{align}
Taking the logarithm and dividing by $2n$,
\begin{equation}
A^{W}(W + \sigma \zeta) - A^{W}(W)
= \frac{1}{n} \log | \det ( I_n + \sigma B ) | .
\label{eq:al_weight_B}
\end{equation}
Let $\lambda_1, \dots, \lambda_n$ be the complex eigenvalues of $B$.
Then $|\lambda_i| \le \| B \|$,
$\mathrm{tr}(B^k) = \sum_i \lambda_i^k$ is real,
$| \mathrm{tr}(B^k) | \le n \| B \|^k$, and
$\log | \det ( I_n + \sigma B ) | = \sum_{i \le n} \log | 1 + \sigma \lambda_i |$.
Define $R$ by
\begin{equation}
\log | \det ( I_n + \sigma B ) |
= \sigma \mathrm{tr}(B) - \frac{\sigma^2}{2} \mathrm{tr}(B^2) + R .
\label{eq:al_R}
\end{equation}
We show that $R \le 9 n \sigma^3 \| B \|^3$ for every value of $\zeta$.
If $\sigma \| B \| \le 1/2$, then $|\sigma \lambda_i| \le 1/2$,
and the series of the principal logarithm gives
\begin{align}
\sum_{i \le n} \log | 1 + \sigma \lambda_i |
&= \mathrm{Re} \sum_{i \le n} \sum_{k \ge 1}
\frac{(-1)^{k+1}}{k} \sigma^k \lambda_i^k
\nonumber \\
&= \sum_{k \ge 1} \frac{(-1)^{k+1}}{k} \sigma^k \mathrm{tr}(B^k) ,
\end{align}
so that
\begin{equation}
| R | \le \sum_{k \ge 3} \frac{n}{k} ( \sigma \| B \| )^k
\le \frac{n}{3} \frac{( \sigma \| B \| )^3}{1 - \sigma \| B \|}
\le \frac{2n}{3} \sigma^3 \| B \|^3 .
\end{equation}
If $\sigma \| B \| > 1/2$, then
$\log | 1 + \sigma \lambda_i | \le \log ( 1 + \sigma \| B \| ) \le \sigma \| B \|$,
so $\log | \det ( I_n + \sigma B ) | \le n \sigma \| B \|$, and from \eqref{eq:al_R}
\begin{equation}
R \le n \sigma \| B \| + n \sigma \| B \| + \frac{n}{2} \sigma^2 \| B \|^2 .
\end{equation}
Because $1 < 2 \sigma \| B \|$ in this case,
$\sigma \| B \| < \sigma \| B \| ( 2 \sigma \| B \| )^2 = 4 \sigma^3 \| B \|^3$
and $\sigma^2 \| B \|^2 < 2 \sigma^3 \| B \|^3$.
Substituting these two bounds gives
$R \le 8 n \sigma^3 \| B \|^3 + n \sigma^3 \| B \|^3 = 9 n \sigma^3 \| B \|^3$.
In both cases $R \le 9 n \sigma^3 \| B \|^3$.

Since $\mathbb E[\zeta] = 0$, $\mathbb E[\mathrm{tr}(B)] = \mathrm{tr}( \mathbb E[\zeta] W^{+} ) = 0$.
By the cyclic property of the trace,
$\mathrm{tr}(B^2) = \mathrm{tr}( \zeta W^{+} \zeta W^{+} )
= \mathrm{tr}( W^{+} \zeta W^{+} \zeta ) = \mathrm{tr}( (W^{+} \zeta)^2 )$.
Taking the expectation of \eqref{eq:al_weight_B} with \eqref{eq:al_R}
and using $\| B \| \le \| \zeta \| \| W^{+} \|$,
\begin{equation}
\mathbb E [ A^{W}(W + \sigma \zeta) ] - A^{W}(W)
\le - \frac{\sigma^2}{2n} \mathbb E \big[ \mathrm{tr} \big( (W^{+} \zeta)^2 \big) \big]
+ 9 \sigma^3 \| W^{+} \|^3 \mathbb E \| \zeta \|^3 .
\label{eq:al_weight_part}
\end{equation}
The expectation on the left is well defined in $[-\infty, \infty)$,
because the positive part of
$\log | \det ( I_n + \sigma B ) |$ is at most $n \sigma \| B \|$,
which is integrable.

\paragraph{Step 6: proof of part 2.}
Adding \eqref{eq:al_weight_part} and \eqref{eq:al_act_part}
according to \eqref{eq:al_two_parts},
\begin{equation}
\mathbb E [ A_l(W + \sigma \zeta) ] - A_l(W)
\le - \sigma^2 c + o(\sigma^2) ,
\end{equation}
where
\begin{equation}
c = \frac{1}{2n} \mathbb E \big[ \mathrm{tr} \big( (W^{+} \zeta)^2 \big) \big]
+ \mathbb E_X \Big[ \frac{1}{n} \sum_{k \le n}
\mathbb E [ (\zeta x_{l-1})_k^2 ] \kappa(z_k(x)) \Big] .
\label{eq:al_c}
\end{equation}
The first term of $c$ is positive by assumption,
and the second term is nonnegative because $\kappa \ge 0$.
So $c > 0$, and $- \sigma^2 c + o(\sigma^2) < 0$
for all sufficiently small $\sigma > 0$.
This proves part 2.
The first term of $c$ comes from the weight part $A^{W}$,
and the second term comes from the activation part $A^{\phi}$.

\paragraph{Step 7: proof of Corollary~\ref{cor:minibatch}.}
Let $N$ be the number of training examples and $b = |\mathcal B|$.
The minibatch consists of $b$ examples $p_1, \dots, p_b$
drawn independently and uniformly from the training set.
Because $\mathbb E_p[g_l(p)] = 0$, \eqref{eq:minibatch_noise_distribution}
reads $\xi_l = \eta \zeta$ with
\begin{equation}
\zeta = - \frac{1}{b} \sum_{i \le b} g_l(p_i) .
\end{equation}
We check the assumptions of part 2 of Theorem~\ref{thm:alignment}
with $\sigma = \eta$.
First, each $p_i$ is uniform on the training set, so
$\mathbb E[ g_l(p_i) ] = \mathbb E_p[ g_l(p) ] = 0$ and $\mathbb E[\zeta] = 0$.
Second, $\zeta$ takes finitely many values,
so it has finite moments of every order.
Third, let $W v = 0$.
The vector $x_{l-1}(p)$ lies in the row space of $W$,
which is the orthogonal complement of the null space of $W$,
so $x_{l-1}(p)^\top v = 0$ and
$g_l(p) v = \delta_p x_{l-1}(p)^\top v = 0$ for every example $p$.
Hence $\zeta v = 0$.

It remains to compute $\mathbb E [ \mathrm{tr}( (W^{+} \zeta)^2 ) ]$.
For two examples $p$ and $q$, write $x_p = x_{l-1}(p)$.
By the cyclic property of the trace,
\begin{align}
\mathrm{tr} \big( W^{+} g_l(p) W^{+} g_l(q) \big)
&= \mathrm{tr} \big( W^{+} \delta_p x_p^\top W^{+} \delta_q x_q^\top \big)
\nonumber \\
&= ( x_q^\top W^{+} \delta_p ) ( x_p^\top W^{+} \delta_q ) .
\end{align}
For $q = p$ this equals
$( x_p^\top W^{+} \delta_p )^2 = \mathrm{tr}( W^{+} g_l(p) )^2 \ge 0$,
because $\mathrm{tr}( W^{+} \delta_p x_p^\top ) = x_p^\top W^{+} \delta_p$.
Expanding the square of $\zeta$,
\begin{equation}
\mathrm{tr} \big( (W^{+} \zeta)^2 \big)
= \frac{1}{b^2} \sum_{i \le b} \sum_{j \le b}
\mathrm{tr} \big( W^{+} g_l(p_i) W^{+} g_l(p_j) \big) .
\end{equation}
For $i \ne j$, the examples $p_i$ and $p_j$ are independent.
This is the place where independent sampling is used: it gives
\begin{equation}
\mathbb E \big[ \mathrm{tr} \big( W^{+} g_l(p_i) W^{+} g_l(p_j) \big) \big]
= \mathrm{tr} \big( W^{+} \mathbb E[g_l(p_i)] W^{+} \mathbb E[g_l(p_j)] \big)
= 0 .
\end{equation}
Only the $b$ terms with $i = j$ remain, and
\begin{equation}
\mathbb E \big[ \mathrm{tr} \big( (W^{+} \zeta)^2 \big) \big]
= \frac{1}{b} \mathbb E_p \big[ \mathrm{tr}( W^{+} g_l(p) )^2 \big]
= \frac{1}{b N} \sum_{p} ( x_p^\top W^{+} \delta_p )^2 .
\label{eq:al_mb_trace}
\end{equation}
By assumption $\mathrm{tr}( W^{+} g_l(p) ) \ne 0$ for at least one $p$,
so \eqref{eq:al_mb_trace} is positive.
Part 2 of Theorem~\ref{thm:alignment} with $\sigma = \eta$
gives $\mathbb E_{\xi_l \sim P_l^{\mathrm{mb}}} [ A_l(W + \xi_l) ] < A_l(W)$
for all sufficiently small $\eta > 0$.

If the minibatch is instead drawn without replacement,
$(p_i, p_j)$ for $i \ne j$ is uniform over ordered pairs of distinct examples.
Using $\sum_p g_l(p) = N \mathbb E_p[g_l(p)] = 0$,
the expectation of the cross term is
\begin{align}
& \frac{1}{N(N-1)} \sum_{p \ne q}
\mathrm{tr} \big( W^{+} g_l(p) W^{+} g_l(q) \big)
\nonumber \\
&= \frac{1}{N(N-1)} \Big[ \mathrm{tr} \Big( \big( W^{+} \sum_p g_l(p) \big)^2 \Big)
- \sum_p \mathrm{tr} \big( (W^{+} g_l(p))^2 \big) \Big]
\nonumber \\
&= - \frac{1}{N(N-1)} \sum_p ( x_p^\top W^{+} \delta_p )^2 ,
\end{align}
and \eqref{eq:al_mb_trace} is multiplied by $(N - b)/(N - 1)$,
which is positive for $b < N$.
The conclusion of the corollary then holds for $b < N$.

\paragraph{Extensions of Corollary~\ref{cor:minibatch}.}
{\em Weight decay.}
At a critical point of the loss with weight decay $\lambda \ge 0$,
the mean gradient is
$\bar g = \mathbb E_p[ g_l(p) ] = - \lambda W$.
Let $W$ have rank $r$, and let $t_p = \mathrm{tr}( W^{+} g_l(p) )$.
Now $\zeta = - \frac{1}{b} \sum_{i \le b} ( g_l(p_i) - \bar g )$,
which again has mean zero.
Because $g_l(p) v = 0$ for every $p$ and every $v$ with $W v = 0$,
also $\bar g v = 0$, and hence $\zeta v = 0$.
The terms with $i \ne j$ vanish as before,
because each $g_l(p_i) - \bar g$ has mean zero, so
\begin{align}
b \, \mathbb E \big[ \mathrm{tr} \big( (W^{+} \zeta)^2 \big) \big]
&= \mathbb E_p \big[ \mathrm{tr} \big( ( W^{+} ( g_l(p) - \bar g ) )^2 \big) \big]
\nonumber \\
&= \mathbb E_p \big[ \mathrm{tr} \big( ( W^{+} g_l(p) )^2 \big) \big]
- \mathrm{tr} \big( ( W^{+} \bar g )^2 \big)
\nonumber \\
&= \mathbb E_p [ t_p^2 ] - \lambda^2 \mathrm{tr} \big( ( W^{+} W )^2 \big)
\nonumber \\
&= \mathbb E_p [ t_p^2 ] - \lambda^2 r .
\end{align}
The third line uses $\mathrm{tr}( ( W^{+} g_l(p) )^2 ) = t_p^2$ from above,
and the last line holds because $W^{+} W$
is the orthogonal projection onto the row space of $W$, which has dimension $r$.
The mean of $t_p$ is
$\mathbb E_p[ t_p ] = - \lambda \mathrm{tr}( W^{+} W ) = - \lambda r$, so
\begin{equation}
b \, \mathbb E \big[ \mathrm{tr} \big( (W^{+} \zeta)^2 \big) \big]
= \mathrm{Var}_p( t_p ) + \lambda^2 r^2 - \lambda^2 r
= \mathrm{Var}_p( t_p ) + \lambda^2 r ( r - 1 ) .
\label{eq:al_mb_trace_wd}
\end{equation}
This is positive when $t_p$ is not the same for all $p$.
Part 2 of Theorem~\ref{thm:alignment} then gives the conclusion
of the corollary for $r = n_l$.
Without replacement, the factor $(N - b)/(N - 1)$ appears as before.

{\em Rank $r < n_l$.}
Let $W = U_r \Sigma V_r^\top$,
where $\Sigma \in \mathbb R^{r \times r}$ contains the nonzero singular values
and $U_r$, $V_r$ have orthonormal columns.
The inputs lie in the row space of $W$.
If the vectors $\delta_p$ also lie in its column space,
then $\zeta = U_r B V_r^\top$ with $B = U_r^\top \zeta V_r$, and
\begin{equation}
W + \eta \zeta = U_r ( \Sigma + \eta B ) V_r^\top .
\end{equation}
The $r$ largest singular values of $W + \eta \zeta$ are those of
the $r \times r$ matrix $\Sigma + \eta B$, and the others are zero.
Step 5 applies to $\Sigma + \eta B$, because $\Sigma$ has full rank,
and
$\mathrm{tr}( ( \Sigma^{-1} B )^2 ) = \mathrm{tr}( ( W^{+} \zeta )^2 )$
because $W^{+} = V_r \Sigma^{-1} U_r^\top$.
By \eqref{eq:al_mb_trace_wd}, the average of $\log s_i$
over the $r$ nonzero singular values decreases in expectation.
Step 4 does not depend on the rank of $W$,
so the activation part does not increase at order $\eta^2$,
and the conclusion holds.

\paragraph{Step 8: the weight part under isotropic noise.}
For Corollary~\ref{cor:isotropic}, $\xi_l = \sigma \zeta$,
where the entries of $\zeta \in \mathbb R^{n \times m}$
are independent standard Gaussian variables.
This $\zeta$ does not vanish on the null space of $W$ when $m > n$,
so we expand the weight part directly.
Write $Y = W + \sigma \zeta$,
\begin{equation}
E_1 = W \zeta^\top + \zeta W^\top \text{ and } E_2 = \zeta \zeta^\top ,
\end{equation}
so that $Y Y^\top = S + \sigma E_1 + \sigma^2 E_2$.
Let $L = \log \det ( Y Y^\top ) - \log \det S$,
so that $A^{W}(W + \sigma \zeta) - A^{W}(W) = L / (2n)$.
We show
\begin{equation}
\mathbb E [ L ] = \sigma^2 ( m - n - 1 ) \mathrm{tr}( S^{-1} ) + o(\sigma^2) .
\label{eq:al_iso_weight}
\end{equation}

{\em Gaussian moments.}
Since $\mathbb E[\zeta_{ij} \zeta_{kl}] = 1$ if $i = k$ and $j = l$
and $0$ otherwise,
$\mathbb E[ \zeta \zeta^\top ] = m I_n$,
and for every $n \times n$ matrix $M$,
$\mathbb E[ \zeta^\top M \zeta ] = \mathrm{tr}(M) I_m$.
Let
\begin{align}
T_1 &= \mathrm{tr}( S^{-1} E_1 ) , \nonumber \\
T_2 &= \mathrm{tr}( S^{-1} E_2 ) , \nonumber \\
T_3 &= \mathrm{tr}( S^{-1} E_1 S^{-1} E_1 ) . \nonumber
\end{align}
The entries of $\zeta$ have mean zero, so $\mathbb E[T_1] = 0$.
From $\mathbb E[\zeta \zeta^\top] = m I_n$,
$\mathbb E[T_2] = m \mathrm{tr}( S^{-1} )$.
Expanding $E_1$ in $T_3$ gives four terms,
\begin{align}
T_3 &= \mathrm{tr}( S^{-1} W \zeta^\top S^{-1} W \zeta^\top )
+ \mathrm{tr}( S^{-1} W \zeta^\top S^{-1} \zeta W^\top )
\nonumber \\
&+ \mathrm{tr}( S^{-1} \zeta W^\top S^{-1} W \zeta^\top )
+ \mathrm{tr}( S^{-1} \zeta W^\top S^{-1} \zeta W^\top ) .
\end{align}
The fourth term is the trace of the transpose of the matrix in the first term
after a cyclic shift, so it equals the first term.
By the cyclic property, the second and the third terms both equal
$\mathrm{tr}( W^\top S^{-1} W \zeta^\top S^{-1} \zeta )$.
Let $P = S^{-1} W$. The first term is
$\sum_{i,j,k,l} P_{ij} \zeta_{kj} P_{kl} \zeta_{il}$,
and its expectation is
$\sum_{i,j} P_{ij}^2 = \mathrm{tr}( P P^\top ) = \mathrm{tr}( S^{-1} S S^{-1} ) = \mathrm{tr}( S^{-1} )$.
The expectation of the second term is
$\mathrm{tr}( W^\top S^{-1} W ) \mathrm{tr}( S^{-1} )
= \mathrm{tr}( S^{-1} W W^\top ) \mathrm{tr}( S^{-1} ) = n \mathrm{tr}( S^{-1} )$.
Hence $\mathbb E[T_3] = 2 \mathrm{tr}( S^{-1} ) + 2 n \mathrm{tr}( S^{-1} )
= 2 (n + 1) \mathrm{tr}( S^{-1} )$, and
\begin{equation}
\mathbb E \Big[ T_2 - \frac{1}{2} T_3 \Big] = ( m - n - 1 ) \mathrm{tr}( S^{-1} ) .
\label{eq:al_iso_coef}
\end{equation}

{\em Expansion on a good event.}
Let $\epsilon_0 = s_{\min}(W)^2 / ( 4 ( \| W \| + s_{\min}(W) ) )$
and let $G$ be the event $\sigma \| \zeta \| \le \epsilon_0$.
Let $H = S^{-1/2} ( \sigma E_1 + \sigma^2 E_2 ) S^{-1/2}$, which is symmetric.
Since $\| S^{-1/2} \| = 1 / s_{\min}(W)$,
\begin{equation}
\| H \| \le \frac{ 2 \| W \| \sigma \| \zeta \| + \sigma^2 \| \zeta \|^2 }{ s_{\min}(W)^2 } .
\label{eq:al_H_bound}
\end{equation}
On $G$, using $\epsilon_0 \le s_{\min}(W)$, the numerator is at most
$\epsilon_0 ( 2 \| W \| + \epsilon_0 ) \le 2 \epsilon_0 ( \| W \| + s_{\min}(W) )
= s_{\min}(W)^2 / 2$,
so $\| H \| \le 1/2$.
Since $Y Y^\top = S^{1/2} ( I_n + H ) S^{1/2}$,
$L = \log \det ( I_n + H ) = \sum_{i \le n} \log ( 1 + \mu_i )$,
where $\mu_i \in [-1/2, 1/2]$ are the eigenvalues of $H$.
By the series of $\log(1 + \mu)$,
\begin{equation}
L = \mathrm{tr}(H) - \frac{1}{2} \mathrm{tr}(H^2) + \rho_H ,
\text{ with }
| \rho_H | \le \sum_{k \ge 3} \frac{n}{k} \| H \|^k \le \frac{2n}{3} \| H \|^3 .
\end{equation}
Substituting the definition of $H$ and the cyclic property of the trace,
$\mathrm{tr}(H) - \frac{1}{2} \mathrm{tr}(H^2) = Q$, where
\begin{equation}
Q = \sigma T_1 + \sigma^2 \Big( T_2 - \frac{1}{2} T_3 \Big)
- \sigma^3 \mathrm{tr}( S^{-1} E_1 S^{-1} E_2 )
- \frac{\sigma^4}{2} \mathrm{tr}( S^{-1} E_2 S^{-1} E_2 ) .
\end{equation}
The coefficients of $\sigma^3$ and $\sigma^4$ are polynomials in the entries
of $\zeta$, so they have finite expectations,
and by \eqref{eq:al_iso_coef} and $\mathbb E[T_1] = 0$,
$\mathbb E[Q] = \sigma^2 (m - n - 1) \mathrm{tr}( S^{-1} ) + O(\sigma^3)$.
By \eqref{eq:al_H_bound}, $\| H \|^3 \le \sigma^3 ( 2 \| W \| \| \zeta \| + \sigma \| \zeta \|^2 )^3 / s_{\min}(W)^6$,
so $\mathbb E [ | \rho_H | \mathbf 1_G ] = O(\sigma^3)$.

{\em Contribution of the complement of $G$.}
Since $L = Q + \rho_H$ on $G$,
\begin{equation}
L = Q + \rho_H \mathbf 1_G + ( L - Q ) \mathbf 1_{G^c} ,
\end{equation}
and it remains to show $\mathbb E [ | L - Q | \mathbf 1_{G^c} ] = o(\sigma^2)$.
By the Cauchy--Schwarz inequality,
$\mathbb E [ | L - Q | \mathbf 1_{G^c} ]
\le ( 2 \mathbb E[L^2] + 2 \mathbb E[Q^2] )^{1/2} \mathbb P(G^c)^{1/2}$.
For the probability, $\| \zeta \| \le \| \zeta \|_F$ and
$\mathbb E [ \exp( \| \zeta \|_F^2 / 4 ) ] = ( 1 - 1/2 )^{- n m / 2} = 2^{n m / 2}$,
so by Markov's inequality
\begin{equation}
\mathbb P(G^c) \le \mathbb P \big( \| \zeta \|_F > \epsilon_0 / \sigma \big)
\le 2^{n m / 2} \exp \big( - \epsilon_0^2 / ( 4 \sigma^2 ) \big) .
\end{equation}
The second moment $\mathbb E[Q^2]$ is a polynomial in $\sigma$.
For $\mathbb E[L^2]$, let $y_1, \dots, y_n$ be the rows of $Y$,
which are independent, with $y_i \sim \mathcal N( w_i, \sigma^2 I_m )$,
where $w_i$ is the $i$-th row of $W$.
Let $d_1 = \| y_1 \|$ and let $d_i$ be the distance from $y_i$
to the span of $y_1, \dots, y_{i-1}$.
By the QR decomposition of $Y^\top$,
$\det( Y Y^\top ) = \prod_{i \le n} d_i^2$.
Because $i - 1 < n \le m$, there is a unit vector $e_i$
orthogonal to $y_1, \dots, y_{i-1}$,
chosen as a measurable function of $y_1, \dots, y_{i-1}$.
Then $d_i \ge | e_i^\top y_i |$, and conditionally on $y_1, \dots, y_{i-1}$,
$e_i^\top y_i \sim \mathcal N( e_i^\top w_i, \sigma^2 )$,
whose density is at most $1 / ( \sigma \sqrt{2 \pi} )$.
So $\mathbb P( d_i < \epsilon ) \le 2 \epsilon / ( \sigma \sqrt{2 \pi} ) \le \epsilon / \sigma$
for every $\epsilon > 0$.
Write $u_- = \max(0, -u)$. For $0 < \sigma < 1$
and $t_0 = ( \log ( 1 / \sigma ) )^2$,
\begin{align}
\mathbb E \big[ ( \log d_i )_-^2 \big]
&= \int_0^\infty \mathbb P \big( d_i < e^{- \sqrt t} \big) dt
\le t_0 + \frac{1}{\sigma} \int_{t_0}^\infty e^{- \sqrt t} dt
\nonumber \\
&= t_0 + \frac{2 ( \sqrt{t_0} + 1 ) e^{- \sqrt{t_0}}}{\sigma}
= \big( \log ( 1 / \sigma ) + 1 \big)^2 + 1 .
\end{align}
For the upper side, $\det( Y Y^\top ) \le \| Y \|^{2n}$
and $\log u \le u$, so $\log \det( Y Y^\top ) \le 2 n \| Y \|$.
For the lower side, $\log \det( Y Y^\top ) = 2 \sum_i \log d_i \ge - 2 \sum_i ( \log d_i )_-$.
Together,
$| \log \det( Y Y^\top ) | \le 2 n \| Y \| + 2 \sum_{i \le n} ( \log d_i )_-$,
and with $\| Y \| \le \| W \| + \sigma \| \zeta \|_F$,
$\mathbb E[L^2]$ is at most a constant times $( 1 + \log ( 1 / \sigma ) )^2$
for $0 < \sigma \le 1/2$.
Hence $\mathbb E [ | L - Q | \mathbf 1_{G^c} ]$ is at most a constant times
$( 1 + \log ( 1 / \sigma ) ) \exp( - \epsilon_0^2 / ( 8 \sigma^2 ) )$,
which is $o(\sigma^3)$.
Collecting the three contributions proves \eqref{eq:al_iso_weight}.
In particular $\mathbb E[A_l(W + \sigma \zeta)]$ is finite.

\paragraph{Step 9: proof of Corollary~\ref{cor:isotropic}.}
For a fixed input, $(\zeta x_{l-1})_k = \sum_j \zeta_{kj} (x_{l-1})_j$
is Gaussian with mean zero and variance $\| x_{l-1} \|^2$,
so $\mathbb E[ (\zeta x_{l-1})_k^2 ] = \| x_{l-1} \|^2$.
Step 4 applies to this $\zeta$, because Steps 3 and 4 do not use
the null space condition, and \eqref{eq:al_act_part} becomes
\begin{equation}
\mathbb E [ A^{\phi}(W + \sigma \zeta) ] - A^{\phi}(W)
= - \sigma^2 \mathbb E_X \Big[ \| x_{l-1} \|^2 \frac{1}{n} \sum_{k \le n}
\kappa(z_k(x)) \Big] + o(\sigma^2) .
\end{equation}
Dividing \eqref{eq:al_iso_weight} by $2n$ and adding,
\begin{align}
& \mathbb E_{\xi_l \sim P_l^{\mathrm{iso}}} [ A_l(W + \xi_l) ] - A_l(W)
\nonumber \\
&= \sigma^2 \Big( \frac{m - n - 1}{2n} \mathrm{tr}( S^{-1} )
- \mathbb E_X \Big[ \| x_{l-1} \|^2 \frac{1}{n} \sum_{k \le n}
\kappa(z_k(x)) \Big] \Big) + o(\sigma^2) .
\end{align}
With $m = n_{l-1}$, $n = n_l$ and $S = W_l W_l^\top$,
the coefficient of $\sigma^2$ is the left side of \eqref{eq:iso_condition}
minus its right side, which is positive by assumption.
So the difference is positive for all sufficiently small $\sigma > 0$,
which proves Corollary~\ref{cor:isotropic}
when $r_l = n_l$.

\paragraph{Step 10: Corollary~\ref{cor:isotropic} for a general rank.}
Let $W$ have rank $r$, with $1 \le r \le \min(n, m)$,
and nonzero singular values $s_1 \ge \dots \ge s_r > 0$.
For $V \in \mathbb R^{n \times m}$ let
$F(V) = \sum_{i \le r} \log s_i(V)$,
so that the weight part of $A_l$ is $F / r$.
When $r = n$, $F(V) = \frac{1}{2} \log \det ( V V^\top )$,
which is the case of Steps 8 and 9.
We show
\begin{equation}
\mathbb E [ F(W + \sigma \zeta) ] - F(W)
= \frac{\sigma^2}{2} ( n + m - 2 r - 1 ) \sum_{i \le r} \frac{1}{s_i^2}
+ o(\sigma^2) .
\label{eq:al_iso_weight_r}
\end{equation}

{\em Reduction to a diagonal matrix.}
Let $W = U \tilde \Sigma V_0^\top$ be a singular value decomposition,
with $U$, $V_0$ orthogonal and $\tilde \Sigma \in \mathbb R^{n \times m}$
having $\tilde \Sigma_{ii} = s_i$ for $i \le r$ and zeros elsewhere.
Singular values do not change under orthogonal transformations,
so $F(W + \sigma \zeta) = F(\tilde \Sigma + \sigma Z)$
with $Z = U^\top \zeta V_0$.
The entries of $Z$ are again independent standard Gaussian variables,
so we may take $W = \tilde \Sigma$.

{\em Smoothness.}
Let $\epsilon_0 = s_r / 4$ and let $\mathcal K$ be the set of $Y$
with $\| Y - \tilde \Sigma \| \le \epsilon_0$.
By Weyl's inequality for singular values,
every $Y \in \mathcal K$ has $s_r(Y) \ge 3 s_r / 4$
and $s_{r+1}(Y) \le s_r / 4$ (if $r < \min(n, m)$).
So the $r$ largest eigenvalues of $Y Y^\top$ lie in
$[9 s_r^2 / 16, (s_1 + \epsilon_0)^2]$ and the others in $[0, s_r^2 / 16]$.
Let $\Gamma$ be a closed contour in the complex plane
that encloses the first interval and not the second.
On a neighborhood of $\mathcal K$,
$P(Y) = \frac{1}{2 \pi i} \oint_\Gamma ( z I_n - Y Y^\top )^{-1} dz$
is the orthogonal projection onto the eigenvectors of the $r$ largest eigenvalues,
it is real analytic in $Y$, and
\begin{equation}
F(Y) = \frac{1}{2} \log \det \big( P(Y) Y Y^\top P(Y) + I_n - P(Y) \big) ,
\end{equation}
because the matrix in the determinant has the eigenvalues
$s_1(Y)^2, \dots, s_r(Y)^2$ and $n - r$ eigenvalues equal to one.
So $F$ is real analytic on a neighborhood of the compact set $\mathcal K$,
its third derivative is bounded there by some constant $6 C$,
and on the event $G = \{ \sigma \| Z \| \le \epsilon_0 \}$, Taylor's theorem gives
\begin{equation}
F(\tilde \Sigma + \sigma Z) = Q + \rho_F , \quad
Q = F(\tilde \Sigma) + \sigma D F [Z] + \frac{\sigma^2}{2} D^2 F [Z, Z] ,
\end{equation}
with $| \rho_F | \le C \sigma^3 \| Z \|^3$.

{\em The second derivative.}
The first derivative $D F [Z]$ is linear in $Z$, so $\mathbb E[ D F [Z] ] = 0$.
Write $Z = \sum_{a, b} Z_{ab} E_{ab}$,
where $E_{ab}$ has a one in entry $(a, b)$ and zeros elsewhere.
The $Z_{ab}$ are independent with mean zero and variance one, so
\begin{equation}
\mathbb E \big[ D^2 F [Z, Z] \big] = \sum_{a, b} D^2 F [E_{ab}, E_{ab}]
= \sum_{a, b} f_{ab}''(0) ,
\quad f_{ab}(t) = F( \tilde \Sigma + t E_{ab} ) .
\end{equation}
Let $|t| < s_r / 2$. There are five cases.
(i) If $a = b \le r$, the singular values of $\tilde \Sigma + t E_{aa}$
are those of $\tilde \Sigma$ with $s_a$ replaced by $s_a + t$,
so $f_{aa}(t) = F(\tilde \Sigma) + \log(1 + t / s_a)$ and $f_{aa}''(0) = - 1 / s_a^2$.
(ii) If $a \ne b$ and $a, b \le r$,
the nonzero singular values of $\tilde \Sigma + t E_{ab}$
are those of its upper left $r \times r$ block $\Sigma + t E_{ab}$,
whose determinant is $\det \Sigma$ because $E_{ab}$ has rank one and
$\mathrm{tr}( \Sigma^{-1} E_{ab} ) = 0$.
So $f_{ab}$ is constant and $f_{ab}''(0) = 0$.
(iii) If $a \le r < b$, the rows of $\tilde \Sigma + t E_{ab}$ are mutually orthogonal,
so its singular values are the norms of its rows.
Row $a$ has norm $( s_a^2 + t^2 )^{1/2}$ and the other rows are unchanged,
so $f_{ab}''(0) = 1 / s_a^2$.
For each $a$ there are $m - r$ such $b$.
(iv) If $b \le r < a$, the same argument with the columns gives
$f_{ab}''(0) = 1 / s_b^2$, and for each $b$ there are $n - r$ such $a$.
(v) If $a, b > r$, the singular values are those of $\tilde \Sigma$
with one zero replaced by $|t| < s_r$,
so the $r$ largest do not change and $f_{ab}''(0) = 0$.
Summing the five cases,
\begin{equation}
\mathbb E \big[ D^2 F [Z, Z] \big]
= ( n + m - 2 r - 1 ) \sum_{i \le r} \frac{1}{s_i^2} .
\end{equation}

{\em Contribution of the complement of $G$.}
As in Step 8, $F = Q + \rho_F \mathbf 1_G + ( F - Q ) \mathbf 1_{G^c}$,
$\mathbb E [ | \rho_F | \mathbf 1_G ] = O(\sigma^3)$,
$\mathbb E [ Q^2 ]$ is a polynomial in $\sigma$,
$\mathbb P(G^c) \le 2^{n m / 2} \exp( - \epsilon_0^2 / (4 \sigma^2) )$,
and it remains to bound $\mathbb E [ F(Y)^2 ]$ for $Y = \tilde \Sigma + \sigma Z$.
From above, $F(Y) \le r \log \| Y \| \le r \| Y \|$.
From below, let $K = \Sigma + \sigma Z_{[r]}$ be the upper left $r \times r$ block of $Y$,
where $Z_{[r]}$ is the upper left block of $Z$.
The singular values of a submatrix do not exceed
the corresponding singular values of the matrix,
so $s_i(Y) \ge s_i(K)$ for $i \le r$, and
$F(Y) \ge \frac{1}{2} \log \det ( K K^\top )$.
The bound on $\mathbb E [ L^2 ]$ in Step 8, applied with $n = m = r$ to $K$,
shows that $\mathbb E [ ( \log \det ( K K^\top ) )^2 ]$
is at most a constant times $( 1 + \log(1 / \sigma) )^2$.
So $\mathbb E [ F(Y)^2 ]$ is bounded in the same way,
and by the Cauchy--Schwarz inequality as in Step 8,
$\mathbb E [ | F - Q | \mathbf 1_{G^c} ] = o(\sigma^3)$.
This proves \eqref{eq:al_iso_weight_r}.

{\em Conclusion.}
Step 4 does not depend on the rank of $W$,
so the activation part changes as in Step 9.
Dividing \eqref{eq:al_iso_weight_r} by $r$ and adding,
\begin{align}
& \mathbb E_{\xi_l \sim P_l^{\mathrm{iso}}} [ A_l(W + \xi_l) ] - A_l(W)
\nonumber \\
&= \sigma^2 \Big( \frac{n + m - 2 r - 1}{2 r} \sum_{i \le r} \frac{1}{s_i^2}
- \mathbb E_X \Big[ \| x_{l-1} \|^2 \frac{1}{n} \sum_{k \le n}
\kappa(z_k(x)) \Big] \Big) + o(\sigma^2) .
\end{align}
With $m = n_{l-1}$, $n = n_l$ and $r = r_l$,
the coefficient of $\sigma^2$ is the left side of \eqref{eq:iso_condition}
minus its right side, which is positive by assumption.
This proves Corollary~\ref{cor:isotropic} for every rank $r_l$.
}

\section{Proof of Theorem~\ref{thm:steady_hessian}}
\label{app:steady_proof}

Write $\epsilon = \eta / |\mathcal B|$ and $\delta = \theta - \theta^*$.
For a twice differentiable function $f$ of $\theta$, define
\begin{equation}
\mathcal G f = - \langle \nabla L, \nabla f \rangle
+ \frac{\epsilon}{2} \mathrm{tr}( C \nabla^2 f ) .
\label{eq:generator}
\end{equation}
Multiplying \eqref{eq:density_evolution} by $f$ and integrating by parts,
as in the derivation of \eqref{eq:steady_rate}, gives
$\frac{d}{dt} \mathbb E_\rho [f] = \mathbb E_\rho [ \mathcal G f ]$.
So a steady state $\pi_\eta$ satisfies
\begin{equation}
\mathbb E_{\pi_\eta} [ \mathcal G f ] = 0 .
\label{eq:stationarity}
\end{equation}
We use \eqref{eq:stationarity} for three choices of $f$:
the products $\delta_i \delta_j$, the coordinates $\delta_i$,
and, through a Taylor expansion, $A_l$.
We assume that \eqref{eq:stationarity} holds for the first two,
which is the case when $\pi_\eta$ decays fast enough
for the boundary terms to vanish.
All expectations below are under $\pi_\eta$,
and $H$, $C$ and the derivatives of $L$ and $A_l$
without an argument are taken at $\theta^*$.

\paragraph{Assumptions.}
$H$ is positive definite,
$\mathbb E \| \delta \|^3 = o(\eta)$ as $\eta \to 0$,
and on the supports of $\pi_\eta$ the derivatives of $L$ up to order four,
of $A_l$ up to order three, and of $C$ of order one are bounded.
By Jensen's inequality,
$\mathbb E \| \delta \| \le ( \mathbb E \| \delta \|^3 )^{1/3} \to 0$.

\paragraph{Step 1: the second moment of $\delta$.}
Because $\nabla L(\theta^*) = 0$, a Taylor expansion gives
\begin{equation}
\partial_i L(\theta) = (H \delta)_i + r_i(\theta)
\text{ with } | r_i(\theta) | \le c \| \delta \|^2 ,
\label{eq:grad_first_order}
\end{equation}
and $C_{ij}(\theta) = C_{ij} + O( \| \delta \| )$.
Take $f = \delta_i \delta_j$.
Then $\partial_k f = \delta_i 1_{k=j} + \delta_j 1_{k=i}$
and $\partial_k \partial_m f = 1_{k=i} 1_{m=j} + 1_{k=j} 1_{m=i}$, so
\begin{equation}
\mathcal G f = - \delta_i \partial_j L - \delta_j \partial_i L
+ \epsilon C_{ij}(\theta) .
\end{equation}
Substituting \eqref{eq:grad_first_order} and taking the expectation,
\eqref{eq:stationarity} becomes
\begin{equation}
\mathbb E [ \delta_i (H \delta)_j ] + \mathbb E [ \delta_j (H \delta)_i ]
= \epsilon C_{ij} + O( \mathbb E \| \delta \|^3 )
+ \epsilon O( \mathbb E \| \delta \| ) .
\end{equation}
With $M = \mathbb E [ \delta \delta^\top ]$,
the left side is the $(i,j)$ entry of $M H + H M$,
and the two remainders are $o(\epsilon)$. Hence
\begin{equation}
H M + M H = \epsilon C + o(\epsilon) .
\label{eq:lyapunov_M}
\end{equation}
Because $H$ is positive definite,
the linear map $X \mapsto H X + X H$ is invertible:
in the eigenbasis of $H$ it multiplies $X_{ij}$
by $\lambda_i + \lambda_j > 0$.
Comparing \eqref{eq:lyapunov_M} with \eqref{eq:lyapunov} gives
\begin{equation}
M = \epsilon S + o(\epsilon)
\text{ with } S_{ij} = \frac{C_{ij}}{\lambda_i + \lambda_j}
\text{ in the eigenbasis of } H .
\label{eq:M_result}
\end{equation}
The diagonal entries show the meaning of \eqref{eq:lyapunov_M}.
In the eigendirection $i$, the drift reduces
$\mathbb E [ \delta_i^2 ]$ at the rate $2 \lambda_i \mathbb E [ \delta_i^2 ]$,
and the diffusion increases it at the rate $\epsilon C_{ii}$.
The two rates are equal when
$\mathbb E [ \delta_i^2 ] = \epsilon C_{ii} / (2 \lambda_i)$.

\paragraph{Step 2: the mean of $\delta$.}
Expand the gradient one order further:
\begin{equation}
\partial_i L(\theta) = (H \delta)_i
+ \frac{1}{2} \sum_{j,k} \partial_i \partial_j \partial_k L \delta_j \delta_k
+ r_i'(\theta)
\text{ with } | r_i'(\theta) | \le c' \| \delta \|^3 .
\label{eq:grad_second_order}
\end{equation}
Take $f = \delta_i$. Then $\nabla^2 f = 0$ and
$\mathcal G f = - \partial_i L$,
so \eqref{eq:stationarity} reads $\mathbb E [ \partial_i L ] = 0$.
With $m = \mathbb E [ \delta ]$ and \eqref{eq:grad_second_order},
\begin{equation}
(H m)_i + \frac{1}{2} \sum_{j,k} \partial_i \partial_j \partial_k L M_{jk}
+ O( \mathbb E \| \delta \|^3 ) = 0 .
\end{equation}
By \eqref{eq:M_result},
$\sum_{j,k} \partial_i \partial_j \partial_k L M_{jk}
= \epsilon \partial_i \mathrm{tr}( \nabla^2 L(\theta) S ) + o(\epsilon)
= \epsilon b_i + o(\epsilon)$,
where the derivative $\partial_i$ acts on $\nabla^2 L(\theta)$
at $\theta = \theta^*$ and $S$ is held fixed. Hence
\begin{equation}
m = - \frac{\epsilon}{2} H^{-1} b + o(\epsilon) ,
\label{eq:m_result}
\end{equation}
which is \eqref{eq:steady_mean}.
In particular $m = O(\epsilon)$, so
$\mathrm{Cov}_{\pi_\eta}(\theta) = M - m m^\top = \epsilon S + o(\epsilon)$,
which is \eqref{eq:steady_cov}.

\paragraph{Step 3: the average of $A_l$.}
A Taylor expansion of $A_l$ at $\theta^*$ gives
\begin{equation}
A_l(\theta) = A_l(\theta^*) + \langle \nabla A_l, \delta \rangle
+ \frac{1}{2} \delta^\top \nabla^2 A_l \delta + O( \| \delta \|^3 ) .
\end{equation}
Taking the expectation and using
\eqref{eq:M_result} and \eqref{eq:m_result},
\begin{align}
\mathbb E [ A_l(\theta) ] - A_l(\theta^*)
&= \langle \nabla A_l, m \rangle
+ \frac{1}{2} \mathrm{tr}( \nabla^2 A_l M ) + o(\epsilon) \nonumber \\
&= \frac{\epsilon}{2} \Big( \mathrm{tr}( \nabla^2 A_l S )
- \langle \nabla A_l, H^{-1} b \rangle \Big) + o(\epsilon) ,
\end{align}
which is \eqref{eq:steady_A}. \qed

{
\section{Proof of Theorem~\ref{thm:rotation}}
\label{app:rotation_proof}

We use the notation of Appendix~\ref{app:steady_proof}:
$\epsilon = \eta / |\mathcal B|$, $\delta = \theta - \theta^*$,
and the operator $\mathcal G$ of \eqref{eq:generator}.
Write $a_l = \nabla A_l(\theta^*)$.

\paragraph{Step 1: the area rate as a steady-state average.}
In Section~\ref{sec:coupling}, $\omega_{pq}$ is the average signed area
that the point $(A_p(\theta_t), A_q(\theta_t))$
sweeps per unit time in the steady state.
Written out, it is
\begin{equation}
\omega_{pq} = \frac{1}{2T} \mathbb E
\int_0^T \big( A_p \, dA_q - A_q \, dA_p \big) ,
\qquad \theta_0 \sim \pi_\eta ,
\end{equation}
where $\theta_t$ follows \eqref{eq:sgd_minibatch_sde},
one step of SGD corresponds to $\eta$ units of $t$,
and $\omega_{pq}$ does not depend on $T$
because $\pi_\eta$ is a steady state.
By It\^o's formula applied to \eqref{eq:sgd_minibatch_sde},
$dA_l = \mathcal G A_l \, dt + dM_l$,
where $M_l$ is a martingale.
The It\^o integral of $A_p$ against $dM_q$ has mean zero, so
$\mathbb E \int_0^T A_p \, dA_q
= \mathbb E \int_0^T A_p \, \mathcal G A_q \, dt$.
Because $\theta_t \sim \pi_\eta$ for every $t$,
the integrand has the same mean at every $t$, and
\begin{equation}
\omega_{pq} = \frac{1}{2}
\mathbb E_{\pi_\eta} \big[ A_p \, \mathcal G A_q
- A_q \, \mathcal G A_p \big] .
\label{eq:rotation_average}
\end{equation}
By \eqref{eq:stationarity} with $f = A_q$ and $f = A_p$,
$\mathbb E_{\pi_\eta}[\mathcal G A_q] = \mathbb E_{\pi_\eta}[\mathcal G A_p] = 0$.
So \eqref{eq:rotation_average} does not change
when $A_p$ and $A_q$ are replaced by
$\bar A_p = A_p - A_p(\theta^*)$ and $\bar A_q = A_q - A_q(\theta^*)$.

\paragraph{Step 2: expansion around $\theta^*$.}
By Taylor's theorem and the bounded derivatives,
$\bar A_l = \langle a_l, \delta \rangle + O(\|\delta\|^2)$
and $\nabla L = H \delta + O(\|\delta\|^2)$.
Substituting into \eqref{eq:generator},
\begin{equation}
\mathcal G A_l = - \langle H \delta, a_l \rangle
+ O(\|\delta\|^2 + \epsilon) .
\end{equation}
Multiplying the two expansions,
\begin{equation}
\bar A_p \, \mathcal G A_q
= - \langle a_p, \delta \rangle \langle H \delta, a_q \rangle
+ O(\|\delta\|^3 + \epsilon \|\delta\|) .
\end{equation}
The first term on the r.h.s.\ equals
$- a_p^\top \delta \delta^\top H a_q$.
Taking the average over $\pi_\eta$ and using
$\mathbb E_{\pi_\eta}[\delta \delta^\top] = \epsilon S + o(\epsilon)$
from \eqref{eq:steady_cov}, it becomes
$- \epsilon \, a_p^\top S H a_q + o(\epsilon)$.
The remainder averages to $o(\epsilon)$,
because $\mathbb E_{\pi_\eta} \|\delta\|^3 = o(\epsilon)$ by assumption
and $\epsilon \, \mathbb E_{\pi_\eta} \|\delta\|
\le \epsilon \, ( \mathbb E_{\pi_\eta} \|\delta\|^3 )^{1/3} = o(\epsilon)$.
Hence
\begin{equation}
\mathbb E_{\pi_\eta} [ \bar A_p \, \mathcal G A_q ]
= - \epsilon \, a_p^\top S H a_q + o(\epsilon) ,
\end{equation}
and, exchanging $p$ and $q$,
$\mathbb E_{\pi_\eta} [ \bar A_q \, \mathcal G A_p ]
= - \epsilon \, a_q^\top S H a_p + o(\epsilon)$.
Since $S$ and $H$ are symmetric,
$a_q^\top S H a_p = a_p^\top H S a_q$.
Substituting the two averages into \eqref{eq:rotation_average},
\begin{equation}
\omega_{pq} = \frac{\epsilon}{2}
\big( a_p^\top H S a_q - a_p^\top S H a_q \big) + o(\epsilon)
= \langle a_p , Q a_q \rangle + o(\eta) ,
\end{equation}
which is part (a).

\paragraph{Step 3: part (b).}
Write $C = C(\theta^*)$.
Substituting \eqref{eq:rotation_Q},
\begin{equation}
H Q + Q H = \frac{\epsilon}{2}
\big( H H S - H S H + H S H - S H H \big)
= \frac{\epsilon}{2} ( H H S - S H H ) .
\end{equation}
Substituting $C = H S + S H$ from \eqref{eq:lyapunov},
\begin{equation}
H C - C H = H H S + H S H - H S H - S H H = H H S - S H H .
\end{equation}
So $H Q + Q H = \frac{\epsilon}{2} ( H C - C H )$.
The map $X \mapsto H X + X H$ is invertible,
because in the eigenbasis of $H$ it multiplies
the entry $X_{ij}$ by $\lambda_i + \lambda_j > 0$.
So $Q$ is the unique solution,
and $Q = 0$ if and only if $H C - C H = 0$.

\paragraph{Step 4: the rate away from a steady state.}
Let $x_t = \theta_t - \theta_c$ follow the linearized dynamics
$d x = - H_c x \, dt + \sqrt{\epsilon} \, C(\theta_c)^{1/2} dB$,
where $H_c$ is symmetric and need not be positive definite,
and let $P_t = \mathbb E [ x_t x_t^\top ]$.
With $a_l = \nabla A_l(\theta_c)$ in this step,
write $y_p = \langle a_p, x \rangle$ and $y_q = \langle a_q, x \rangle$.
By It\^o's formula,
$\mathbb E [ y_p \, d y_q ] = - a_p^\top P_t H_c a_q \, dt$
and
$\mathbb E [ y_q \, d y_p ] = - a_q^\top P_t H_c a_p \, dt
= - a_p^\top H_c P_t a_q \, dt$.
So the mean rate of signed area is
\begin{equation}
\frac{1}{2 \, dt} \mathbb E [ y_p \, d y_q - y_q \, d y_p ]
= \frac{1}{2} \big\langle a_p , ( H_c P_t - P_t H_c ) a_q \big\rangle .
\end{equation}
No steady state and no sign of the eigenvalues of $H_c$ is used.

\paragraph{Step 5: the steady state near a minimum.}
If the weights do stay near the minimum $\theta^*$
and reach the steady state,
the matrix $Q$ of \eqref{eq:rotation_Q}
has a simple form in an orthonormal eigenbasis $u_i$ of $H$,
with eigenvalues $\lambda_i > 0$:
\begin{equation}
u_i^\top Q u_j = \frac{\eta}{2 |\mathcal B|} \,
C_{ij}(\theta^*) \,
\frac{\lambda_i - \lambda_j}{\lambda_i + \lambda_j} .
\label{eq:rotation_eigen}
\end{equation}
To see this, note that
$u_i^\top ( H S - S H ) u_j = ( \lambda_i - \lambda_j ) S_{ij}$,
and $S_{ij} = C_{ij} / ( \lambda_i + \lambda_j )$
(footnote to Theorem~\ref{thm:steady_hessian}).
Multiplying by $\epsilon / 2$ gives \eqref{eq:rotation_eigen}.

By \eqref{eq:rotation_eigen}, a pair of eigenvectors $u_i, u_j$ contributes
when the noise moves the weights along both of them together,
$C_{ij} \neq 0$,
and the loss is curved differently along them,
$\lambda_i \neq \lambda_j$.
After such a move, the weights return to $\theta^*$
faster along the steeper direction.
So the layer whose $A_l$ depends on the steeper direction
returns first, and is ahead of the other layer.
The simplest case makes this exact.
\begin{corollary}
\label{cor:leader}
If $\nabla A_p$ and $\nabla A_q$ are eigenvectors of $H$
with eigenvalues $h_p$ and $h_q$, then
\begin{equation}
\omega_{pq} = \frac{\eta}{2 |\mathcal B|} \,
\frac{h_p - h_q}{h_p + h_q} \,
\big\langle \nabla A_p , C(\theta^*) \nabla A_q \big\rangle
+ o(\eta) .
\label{eq:leader}
\end{equation}
\end{corollary}
\begin{proof}
Let $H a_p = h_p a_p$ and $H a_q = h_q a_q$. Then
\begin{equation}
\langle a_p , ( H S - S H ) a_q \rangle
= ( h_p - h_q ) \, a_p^\top S a_q ,
\end{equation}
and multiplying \eqref{eq:lyapunov} by $a_p^\top$ from the left
and by $a_q$ from the right gives
$( h_p + h_q ) \, a_p^\top S a_q = a_p^\top C a_q$.
Substituting into part (a) of Theorem~\ref{thm:rotation}
gives \eqref{eq:leader}.
\end{proof}
When the noise moves $A_p$ and $A_q$ in the same sense,
$\langle \nabla A_p , C \nabla A_q \rangle > 0$,
the layer with the steeper loss is ahead.

\paragraph{Why the layers are coupled, and why $C(\theta^*)$ differs from $H$.}
\label{app:noise_curvature}
A change of $W_p$ changes the inputs of the layers after layer $p$
and the gradients that reach the layers before it,
so the block of $H$ between the weights of layers $p$ and $q$ is in general not zero.
The gradients of one training input in different layers
share the same back-propagated signal,
so the corresponding block of $C(\theta^*)$ is in general not zero either.
If $H$ and $C(\theta^*)$ were both block diagonal over the layers,
$S$ and $Q$ would be block diagonal as well,
and the weights of different layers would not turn around each other.
The coupling is therefore necessary for the rotation between layers,
but it is not sufficient:
if $C(\theta^*)$ is proportional to $H$, then $Q = 0$ by part (b) of Theorem~\ref{thm:rotation}.

The squared loss shows why $C(\theta^*)$ and $H$ are in general not proportional.
For a network with a scalar output $f(x; \theta)$
and the squared loss $\frac{1}{2} r(x)^2$ of a training input $x$,
with residual $r(x) = f(x; \theta) - y(x)$,
the gradient of the loss on $x$ is $r(x) \nabla_\theta f(x; \theta)$,
so at $\theta^*$
\begin{equation}
\begin{aligned}
C(\theta^*) & = \mathbb E_x \big[ r(x)^2 \nabla_\theta f(x; \theta) \nabla_\theta f(x; \theta)^\top \big] - \bar g \bar g^\top , \\
H & = \mathbb E_x \big[ \nabla_\theta f(x; \theta) \nabla_\theta f(x; \theta)^\top \big]
+ \mathbb E_x \big[ r(x) \nabla^2_\theta f(x; \theta) \big] ,
\end{aligned}
\end{equation}
where $\mathbb E_x$ is the average over the training inputs,
$\bar g = \mathbb E_x [ r(x) \nabla_\theta f(x; \theta) ]$,
and the Hessian of a weight decay term, if any, is added to $H$.
The noise weights the outer product $\nabla_\theta f \nabla_\theta f^\top$ of each input
by its squared residual,
while the first term of the curvature weights all inputs equally.
So $C(\theta^*)$ is proportional to $H$
only when all inputs have residuals of the same size
and the second term of $H$ is negligible.
The coupling lets one layer move another,
and the difference between the two weightings
fixes the order in which they move.

}

\section{Experimental Details}
\subsection{Single-Layer Test of Theorem~\ref{thm:alignment}}
\label{app:single_layer}

{
The layer is $x \mapsto \phi(W x)$,
with $W \in \mathbb R^{4 \times 10}$ of rank $r = 4$.
Let $U \in \mathbb R^{4 \times 4}$ and $V \in \mathbb R^{10 \times 10}$
be the Q-matrices in the QR decompositions of two matrices
with elements drawn independently from $\mathcal N(0, 1)$.
The weight matrix is
\begin{equation}
W = \sum_{i \le 4} s_i u_i v_i^\top ,
\end{equation}
where $u_i$ and $v_i$ are the columns of $U$ and $V$,
and $(s_1, \dots, s_4) = (1.6, 1.33, 1.07, 0.8)$.
The row space of $W$ is spanned by $v_1, \dots, v_4$.

\paragraph{Data.}
The data set has $60$ examples $(x_p, y_p)$.
The inputs are
\begin{equation}
x_p = \sum_{i \le 4} a_{p,i} v_i + c \sum_{i > 4} a_{p,i} v_i ,
\end{equation}
where $a_{p,i} \sim \mathcal N(0, 0.36)$ independently.
The scalar $c \in [0, 1]$ controls
the component of the inputs outside the row space of $W$.
At $c = 0$ the inputs lie in the row space.
The targets are produced by the teacher $W$ with additive noise,
\begin{equation}
y_p = \phi(W x_p) + e_p ,
\end{equation}
where the elements of $e_p \in \mathbb R^4$ are drawn
independently from $\mathcal N(0, 1)$.

\paragraph{Task.}
The loss of example $p$ is
$\ell_p(W) = \frac{1}{2} \| \phi(W x_p) - y_p \|^2$.
Its gradient at the teacher $W$ is $g_p = \delta_p x_p^\top$
with $\delta_p = - \phi'(z_p) \odot e_p$ and $z_p = W x_p$.
To make $W$ a critical point of the full loss,
we adjust the noise for each unit $k$:
$e_{p,k}$ is replaced by $e_{p,k} - m_k^\top x_p$,
where $m_k$ is the weighted least-squares regression
of $e_{\cdot,k}$ on $x$ with weights $\phi'(z_{p,k})$.
After this step the full gradient
$\frac{1}{60} \sum_p g_p$ is zero,
and an SGD step at $W$ consists of the minibatch noise.

\paragraph{Perturbations.}
The minibatch noise is
$\xi = - h \frac{1}{4} \sum_{p \in \mathcal B} g_p$,
where $\mathcal B$ has $4$ examples drawn with replacement
and $h$ is the step size.
The isotropic noise is $\xi = h \zeta$,
where the elements of $\zeta \in \mathbb R^{4 \times 10}$
are drawn independently from $\mathcal N(0, 1)$.
We use $h = 2 \times 10^{-3}$ for $\tanh$.
For $\mathrm{ReLU}$ we use $h = \min_{p,k} |z_{p,k}| / 60$,
so that the perturbation does not change the sign of
a pre-activation.

\paragraph{Measurement.}
$A$ is the mean of $\log s_i$ over the four singular values,
plus the mean of $\log \phi'(z_{p,k})$
over the $60$ examples and the $4$ units.
For $\mathrm{ReLU}$ we set $\log \phi'(z) = \log 10^{-3}$
for $z \le 0$.
For each draw of $\xi$ we compute
$\frac{1}{2} (A(W + \xi) + A(W - \xi)) - A(W)$.
The reported value is the mean over $1.5 \times 10^5$ draws,
divided by $h^2 / 4$ for the minibatch noise
and by $h^2$ for the isotropic noise.
The standard error is computed from $150$ groups
of $1000$ draws.
The test is repeated for $11$ values of $c$
equally spaced between $0$ and $1$,
with the same $U$, $V$, $a_{p,i}$ and $e_p$ before adjustment.
}

\subsection{Perturbing One Layer of a Trained Network}
\label{app:trained_layers}

{
\paragraph{Networks.}
The networks have eight weight matrices
and the $\mathrm{tanh}$ activation after the first seven.
The input has $256$ dimensions and the output $64$.
The equal-width networks have seven hidden layers of width $128$.
The narrowing network has hidden widths
$200, 170, 144, 123, 104, 89, 75$.

\paragraph{Training.}
The task is to predict $y = T x + \epsilon$ from $x \in \mathbb R^{256}$.
The elements of $x$ are drawn independently from $\mathcal N(0, 1)$,
$T \in \mathbb R^{64 \times 256}$ is a fixed matrix
with elements drawn independently from $\mathcal N(0, 0.5^2)$,
and the elements of $\epsilon$ are drawn independently
from $\mathcal N(0, 0.05^2)$.
The loss is the mean squared error.
SGD uses minibatches of $128$ new examples
and the learning rate $\eta = 0.1$.
The gradient is rescaled when its norm exceeds $18$.
The equal-width networks are trained for $2 \times 10^6$ steps
with weight decay $0.01$ or $0.001$,
with two random seeds for each value, four networks in total.
The narrowing network is trained for $5 \times 10^6$ steps
without weight decay, with one seed.

\paragraph{Perturbations.}
The measurement is made at steps
$3 \times 10^4$, $10^5$, $3 \times 10^5$, $10^6$, $2 \times 10^6$
for the equal-width networks, and at
$3 \times 10^4$, $3 \times 10^5$, $10^6$, $2 \times 10^6$,
$3 \times 10^6$, $4 \times 10^6$, $5 \times 10^6$
for the narrowing network.
The full gradient is estimated by the average over
$400$ batches of $1024$ examples.
A sample of the minibatch noise $\xi_l$ is the gradient
of a minibatch of $128$ examples minus the full gradient,
restricted to layer $l$.
The isotropic noise is a matrix with independent
standard Gaussian elements,
rescaled to the Frobenius norm of $\xi_l$.
For each of $400$ samples we replace $W_l$
by $W_l \pm \eta \xi$, keep the other layers,
and average the change of $A_l$ over the two signs.

\paragraph{Measurement.}
$A_l$ is the mean of $\log s_i$ over the $r_l$ largest
singular values of $W_l$, plus the mean of $\log \phi'$
over the units of the layer and $2048$ new inputs.
For the equal-width networks $r_l$ is the number of
singular values larger than $0.1 s_1$.
It is $23$ in all layers for weight decay $0.01$,
and between $40$ and $69$ in layers $2$ to $7$
for weight decay $0.001$.
For the narrowing network $r_l = n_l$.
The share of the inputs outside the row space of $W_l$
is the share of the squared norm of the inputs to layer $l$
outside the span of the first $r_l$ right singular vectors.

\paragraph{Results.}
In layers $2$ to $7$, $\Delta A_l$ under the minibatch noise
is negative in all networks at all measured steps.
Its size is between $5 \times 10^{-6}$ and $3 \times 10^{-4}$
in the equal-width networks and between
$3 \times 10^{-4}$ and $6 \times 10^{-4}$ in the narrowing network,
and at least $68$ times its standard error.
Under the isotropic noise $\Delta A_l$ is positive,
except in layer $7$ of the two networks with weight decay $0.01$,
where it is $-1.3 \times 10^{-7}$.
In layer $1$, $\Delta A_1$ under the minibatch noise is positive
in all networks at all measured steps.
After $3 \times 10^5$ steps the measured values vary little.
In layer $2$ of the narrowing network, for example,
$\Delta A_2$ under the minibatch noise lies between
$-6.3 \times 10^{-4}$ and $-5.0 \times 10^{-4}$ at all seven measured steps,
and under the isotropic noise it decreases from
$4.5 \times 10^{-3}$ at step $3 \times 10^4$ to $3.8 \times 10^{-3}$
at step $3 \times 10^5$ and stays near $4 \times 10^{-3}$ afterwards.
The share of the inputs outside the row space of $W_l$
changes by at most $0.003$ over the measured steps.
}

\subsection{Steady State of a Small Network}
\label{app:steady_small_net}

{
The network has three weight matrices,
of widths $8, 4, 2, 1$, and the $\tanh$ activation
after the first two.
The data set has $512$ examples,
with targets from a teacher network of the same shape
plus Gaussian noise.
The loss is the squared loss with weight decay $0.02$.
The minimum $\theta^*$ is found by full-batch gradient descent;
the eigenvalues of $H$ range from $0.027$ to $3.82$.
SGD starts from $\theta^*$ with minibatches of $4$ examples
drawn with replacement.
$\mathbb E[A_l]$ is the average over $128$ independent runs
and the last three quarters of each run.
}

{
\paragraph{Contribution of each direction.}
Let $u_i$ be the orthonormal eigenvectors of $H$,
$H u_i = \lambda_i u_i$.
Since $\sum_i u_i u_i^\top = I$ and $S$ is symmetric,
\begin{align}
\mathrm{tr}( \nabla^2 A_l S )
&= \sum_i \sum_j
( u_i^\top \nabla^2 A_l u_j ) ( u_i^\top S u_j ) ,
\nonumber \\
\langle \nabla A_l, H^{-1} b \rangle
&= \sum_i \frac{ ( u_i^\top \nabla A_l ) ( u_i^\top b ) }
{ \lambda_i } .
\nonumber
\end{align}
Substituting both into \eqref{eq:steady_A},
the predicted change of $A_l$ is
$\frac{\eta}{2 |\mathcal B|} \sum_i p_{l,i}$, where
\begin{equation}
p_{l,i} = \sum_j
( u_i^\top \nabla^2 A_l u_j ) ( u_i^\top S u_j )
- \frac{ ( u_i^\top \nabla A_l ) ( u_i^\top b ) }
{ \lambda_i }
\label{eq:steady_split}
\end{equation}
is proportional to the contribution of the direction $u_i$.
The first part comes from the spread of the weights,
and the second part from the shift
of their average position along $u_i$.
Fig.~\ref{fig:steady_small_net}(B) shows
the sum of $p_{l,i}$ over each group of eigenvalues,
divided by the sum over all directions.
}

\subsection{Pairs of Layers in the Eight-Layer Network}
\label{app:layer_pairs}

{
Fig.~\ref{fig:layer_pairs} extends
Fig.~\ref{fig:coupled_layers}(A) to all ten pairs
among layers $3$ to $7$ of the same network.
In each plane the horizontal axis is the layer closer to the input.
The streamlines run counterclockwise in all ten planes,
so the layer closer to the input is ahead in each pair.
The four runs, with different random seeds,
give nearly the same number of turns.
The pairs that contain layer $3$ turn most often,
$7$ to $10$ times in $10{,}000$ steps,
and layers $6$ and $7$ turn about once.

The network has widths
$256, 200, 170, 144, 123, 104, 89, 75, 64$
from the input to the output,
and is trained by SGD without momentum or weight decay,
with learning rate $0.05$ and minibatches of $128$ examples.
The mean log singular value of each layer
is recorded every $2$ steps after step $10^6$.
Its running mean over $10{,}000$ steps is subtracted.
The velocity at step $t$ is the displacement
between steps $t - 200$ and $t + 200$, divided by $400$.

The mean velocity at a point of the plane is a kernel average
of the velocities of the records near that point.
We cover the plane with a grid of $51 \times 51$ square cells,
from $-3.5$ to $3.5$ standard deviations along each axis.
In each cell we add up the velocities of the records that fall into it,
and we count these records.
Both the sum and the count are smoothed with a Gaussian kernel
whose width is $0.35$ standard deviations,
and the mean velocity is the smoothed sum divided by the smoothed count.
The records of the four runs are pooled.
Streamlines are drawn only where the density of records
is at least $0.01$ per unit area.
Panels B and C of Fig.~\ref{fig:coupled_layers}
use the same averaging;
in Panel B the grid extends to $\pm 4$ standard deviations.

\begin{figure}[h]
\centering
\includegraphics[width=128mm]{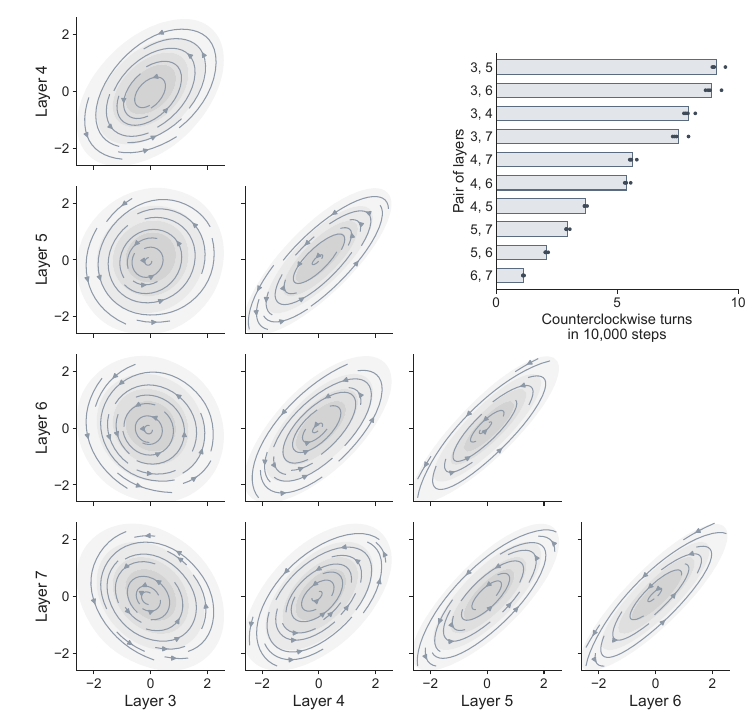}
\caption{Pairs of layers in the eight-layer network.
Axes: mean log singular value of the two layers,
in standard deviations.
Streamlines: mean velocity, four runs.
Top right: number of turns, mean (bar) and four runs (dots).}
\label{fig:layer_pairs}
\end{figure}
}

\subsection{Batch Size after a Loss Spike}
\label{app:spike_batch}

{
The small residual network of Fig.~\ref{fig:coupled_layers}(B)
is trained again for $70{,}000$ steps with batch size $128$,
and the weights and the momentum are saved every $50$ steps.
This run has $8$ loss spikes.
From the state right after each spike,
training is continued for $2{,}000$ steps in two ways:
with batch size $128$ and new minibatches, four times,
and with batch size $2{,}048$, once.
All other settings are those of the run.
Fig.~\ref{fig:spike_batch} shows the result.
After every spike,
the continuations with batch size $128$
circle counterclockwise, as the run itself does,
while the continuation with batch size $2{,}048$
returns without circling.

We also measured the largest eigenvalue of the Hessian
of the full training loss with weight decay around one spike.
It is $28$ at $300$ steps before the spike and $163$ at the spike,
far below $2 (1 + \mu) / \eta = 760$,
the stability limit of full-batch gradient descent
with learning rate $\eta = 0.005$ and momentum $\mu = 0.9$
\citep{Cohen2021}.
Without the minibatch noise,
this learning rate is therefore stable around the spike.

\begin{figure}[h]
\centering
\includegraphics[width=\textwidth]{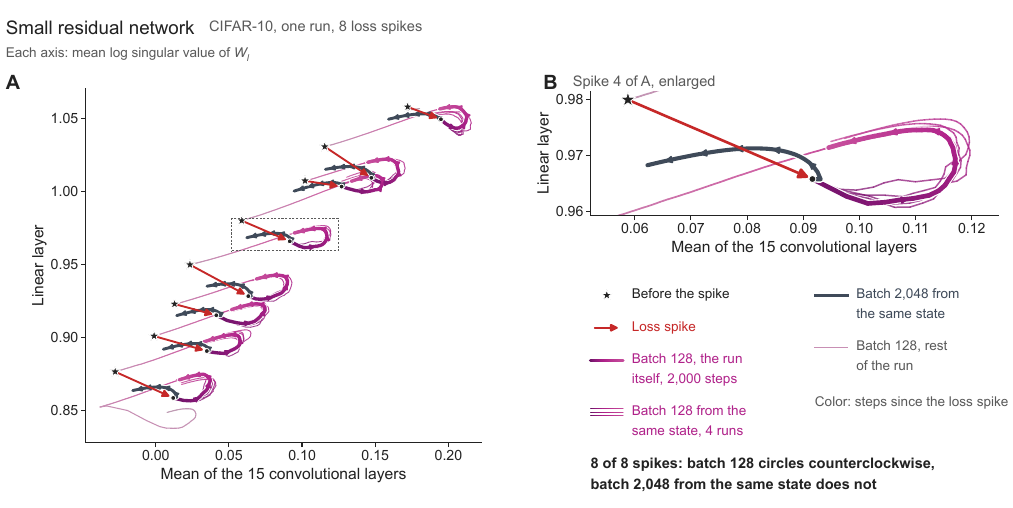}
\caption{After each loss spike, training with the smaller batch circulates.
(A) The whole run in the plane of Fig.~\ref{fig:coupled_layers}(B),
with absolute values of the mean log singular values.
Red arrows: the $8$ loss spikes.
(B) The fourth spike, enlarged.}
\label{fig:spike_batch}
\end{figure}
}

\subsection{The Area Rate away from a Steady State}
\label{app:offsteady}

{
Step~4 of Appendix~\ref{app:rotation_proof} gives the mean rate of signed area
at each time $t$, without a steady state
and without a sign condition on the eigenvalues of $H_c$.
We test it on the small network of Appendix~\ref{app:steady_small_net}
($42$ parameters, minibatches of $4$ examples drawn with replacement, weight decay $0.02$)
at two critical points of the same loss:
the minimum $\theta^*$, where the eigenvalues of $H$ range from $0.0271$ to $3.821$,
and a saddle point $\theta_s$, found by Newton's method,
where they range from $-0.0801$ to $3.873$.
For SGD with step size $\eta$, the linearized dynamics is
$x_{k+1} = (I - \eta H_c) x_k - \eta \xi_k$,
where $\xi_k$ is the minibatch noise with covariance $C(\theta_c)/|\mathcal B|$.
So $P_{k+1} = (I - \eta H_c) P_k (I - \eta H_c) + (\eta^2 / |\mathcal B|) C(\theta_c)$,
and the predicted area per step is
$\frac{\eta}{2} \langle a_p, (H_c P_k - P_k H_c) a_q \rangle$,
the discrete form of Step~4.
We run $40{,}000$ independent replicas of SGD from the same initial distribution,
measure $A_l$ from its mean over the replicas at the same step,
and take $P_0$ as the measured covariance at step $0$.
Table~\ref{tab:offsteady} gives the ratio of the measured to the predicted area
swept from step $0$ to step $k$.

From $\theta^*$, the covariance builds up from zero,
and the ratio for the pair $(2, 3)$ is $0.911 \pm 0.005$ (std err) at step $3{,}000$.
In the steady state of the same network with the same $\eta$ and $|\mathcal B|$,
the measured ratio is $0.897 \pm 0.003$,
and it tends to $1.003 \pm 0.003$ as $\eta / |\mathcal B| \to 0$
(quadratic fit over $12$ settings with $\eta / |\mathcal B| \le 0.01$).
So the remaining $9\%$ is the correction of order $\eta / |\mathcal B|$
that is already present in the steady state.
Doubling $\eta$ to $0.04$ gives $0.788 \pm 0.006$ from $\theta^*$
and $0.790 \pm 0.003$ in the steady state.
The pairs $(1, 2)$ and $(1, 3)$ sweep areas $16$ and $45$ times smaller than the pair $(2, 3)$;
their ratios from $\theta^*$ at step $3{,}000$,
$0.606 \pm 0.040$ and $1.598 \pm 0.079$,
are close to their steady-state ratios $0.672 \pm 0.025$ and $1.741 \pm 0.044$.
After a displacement with $P_0 = \kappa C(\theta^*)$,
which does not commute with $H$,
where the scalar $\kappa$ makes $\mathrm{tr}(P_0)$ equal to the trace
of the steady-state covariance,
and after a loss spike made by $12$ steps of full-batch gradient descent
with step size $0.6 > 2 / 3.821$,
the ratio for the pair $(2, 3)$ reaches the same value.

The prediction also separates the area swept by the relaxation of $P_0$,
which is finite in total, from the area added by the noise,
which grows linearly in $k$.
We measure the relaxation part as the difference between a run with the initial displacement
and a run that uses the same minibatches without it.
For the displacement and the pair $(2, 3)$, this part is
$(-2.75 \pm 0.31) \times 10^{-6}$ at step $3{,}000$, against the prediction $-3.77 \times 10^{-6}$,
while the noise part is $-4.06 \times 10^{-4}$.
After the loss spike, for the pair $(1, 2)$, the relaxation part is
$(-9.30 \pm 0.55) \times 10^{-6}$, against the prediction $-9.88 \times 10^{-6}$.
At the saddle point, the ratios at step $100$ are $0.910$ to $0.993$ for the three pairs.
Along the eigenvector with eigenvalue $-0.0801$,
the linearized displacement is multiplied by $(1 + 0.02 \times 0.0801)^k$,
which is $1.6$ at $k = 300$ and $11.0$ at $k = 1{,}500$,
so the replicas move away from $\theta_s$, the point where the linearization is taken;
after step $300$ the ratio of the pair $(1, 2)$ decreases to $0.501$ at step $1{,}500$,
and the ratio of the pair $(2, 3)$ stays between $0.910$ and $0.940$.

\begin{table}[h]
\centering
\caption{Measured over predicted area swept from step $0$ to step $k$,
$\pm$ std err over $40{,}000$ replicas, divided by the prediction.
The steady-state ratio is the same ratio in the steady state at the minimum,
from independent long runs.
Linear steady state: $P_0$ is the steady state of the linearized SGD.
Displacement: $P_0 = \kappa C(\theta^*)$.}
\label{tab:offsteady}
\small
\begin{tabular}{llccccc}
\toprule
Start & Pair & $k = 100$ & $300$ & $1{,}000$ & $1{,}500$ & $3{,}000$ \\
\midrule
\multicolumn{7}{l}{Minimum $\theta^*$, $\eta = 0.02$, $|\mathcal B| = 4$; steady-state ratio of the pair $(2,3)$: $0.897 \pm 0.003$} \\
At $\theta^*$ & $(2,3)$ & $0.931 \pm 0.030$ & $0.914 \pm 0.018$ & $0.908 \pm 0.010$ & $0.911 \pm 0.008$ & $0.911 \pm 0.005$ \\
Linear steady state & $(2,3)$ & $0.899 \pm 0.032$ & $0.910 \pm 0.019$ & $0.907 \pm 0.010$ & $0.910 \pm 0.008$ & $0.910 \pm 0.005$ \\
Displacement & $(2,3)$ & $0.885 \pm 0.028$ & $0.897 \pm 0.018$ & $0.904 \pm 0.010$ & $0.908 \pm 0.008$ & $0.909 \pm 0.005$ \\
After a loss spike & $(2,3)$ & $0.581 \pm 0.116$ & $0.809 \pm 0.036$ & $0.876 \pm 0.012$ & $0.888 \pm 0.009$ & $0.897 \pm 0.006$ \\
\midrule
\multicolumn{7}{l}{Minimum $\theta^*$, $\eta = 0.04$, $|\mathcal B| = 4$; steady-state ratio of the pair $(2,3)$: $0.790 \pm 0.003$} \\
At $\theta^*$ & $(2,3)$ & $0.780 \pm 0.027$ & $0.777 \pm 0.016$ & $0.785 \pm 0.008$ & $0.788 \pm 0.006$ & \\
\midrule
\multicolumn{7}{l}{Saddle point $\theta_s$, smallest eigenvalue $-0.0801$, $\eta = 0.02$, $|\mathcal B| = 4$} \\
At $\theta_s$ & $(1,2)$ & $0.923 \pm 0.024$ & $0.863 \pm 0.014$ & $0.701 \pm 0.008$ & $0.501 \pm 0.009$ & \\
 & $(1,3)$ & $0.993 \pm 0.044$ & $0.962 \pm 0.032$ & $0.824 \pm 0.021$ & $1.072 \pm 0.020$ & \\
 & $(2,3)$ & $0.910 \pm 0.041$ & $0.921 \pm 0.026$ & $0.940 \pm 0.014$ & $0.921 \pm 0.010$ & \\
\bottomrule
\end{tabular}
\end{table}
}

\subsection{The Area Rate in the Small Residual Network}
\label{app:real_rotation}

{
We apply Step~4 of Appendix~\ref{app:rotation_proof}
to the small residual network of Fig.~\ref{fig:coupled_layers}(B),
which has $15$ convolutional layers and one linear layer
and is trained with learning rate $0.005$, momentum $0.9$ and weight decay $5 \times 10^{-4}$,
so that the effective step size is $\eta = 0.005 / (1 - 0.9) = 0.05$.
From the weights and the momentum at $8$ steps of the run of Appendix~\ref{app:spike_batch}
that are not near a loss spike,
training is continued for $2{,}000$ steps with batch size $128$ and, separately, with batch size $2{,}048$.
In each window, $\theta_r$ is the mean of the weights,
$P$ is the measured second moment of $\theta - \theta_r$,
and $a_l = \nabla A_l(\theta_r)$ and $H a_l$ are computed with the Hessian $H$
of the full training loss plus weight decay at $\theta_r$.
We compare the area that each pair of layers sweeps per step
with $\frac{\eta}{2} \langle a_p, (H P - P H) a_q \rangle$
for the $120$ pairs among the $16$ layers.
With batch size $2{,}048$ the correlation is $0.986$,
the slope of a fit through the origin is $0.92$,
and the signs agree in $940$ of the $960$ comparisons.
With batch size $128$ the correlation is $0.81$ and the slope is $0.79$.

To isolate the part driven by the minibatch noise,
we run $115$ to $143$ replicas with batch size $128$ and $18$ with batch size $2{,}048$
from the same state in $4$ of the windows,
subtract from $\theta$ and from $A_l$ their mean over the replicas at the same step,
and compare the area from step $500$ on with the formula,
where $P$ is now the covariance over the replicas.
For the mean of the convolutional layers and the linear layer,
the noise-driven area is positive, that is, counterclockwise, in $4$ of the $4$ windows,
and the measured and predicted areas agree within their std err in $3$ of them.
With batch size $2{,}048$ the measured area is within $1.2$ std err of zero.

}

\subsection{Layers during Grokking}
\label{app:grokking}

{
The task is $(a + b) \bmod 59$.
The input is the two one-hot vectors of $a$ and $b$, concatenated and multiplied by $\sqrt{59}$,
and a random half of the $3{,}481$ pairs is the training set.
The networks have three weight matrices, hidden width $256$, no biases,
and $\tanh$ or ReLU activations,
and are trained with the cross-entropy loss by SGD with weight decay,
with step size $0.3$, weight decay $0.003$ and minibatches of $128$ examples.
In this setting, training accuracy reaches $99\%$ at step $600$ ($\tanh$) and $350$ (ReLU),
and test accuracy reaches $99\%$ at step $9{,}943$ and $8{,}329$.
Fig.~\ref{fig:grokking} shows the mean log singular value of each $W_l$,
as in Fig.~\ref{fig:coupled_layers},
measured from its value when training accuracy reaches $99\%$.

After the training set is memorized, the mean log singular value of each of the three layers starts to decrease
while test accuracy is still zero.
When test accuracy first exceeds $1\%$, at step $3{,}150$ ($\tanh$) and $4{,}619$ (ReLU),
it has changed by $-0.18$, $-1.20$, $-0.27$ ($\tanh$)
and by $-0.50$, $-1.48$, $-0.33$ (ReLU) in layers $1$, $2$, $3$.
While test accuracy rises from $10\%$ to $90\%$,
the change in layer $2$ goes from $-1.57$ to $-2.85$ ($\tanh$)
and from $-1.80$ to $-2.96$ (ReLU),
and layer $2$ decreases the most of the three layers.
While test accuracy rises from $1\%$ to $99\%$,
$S_l$ changes by $-0.77$, $-2.98$, $-1.58$ ($\tanh$)
and by $-0.55$, $-2.03$, $-1.03$ (ReLU) in layers $1$, $2$, $3$,
and the log Frobenius norm of $W_l$ changes by $-0.18$, $-0.14$, $-0.18$ and by $-0.19$, $-0.19$, $-0.18$.

\begin{figure}[h]
\centering
\includegraphics[width=\textwidth]{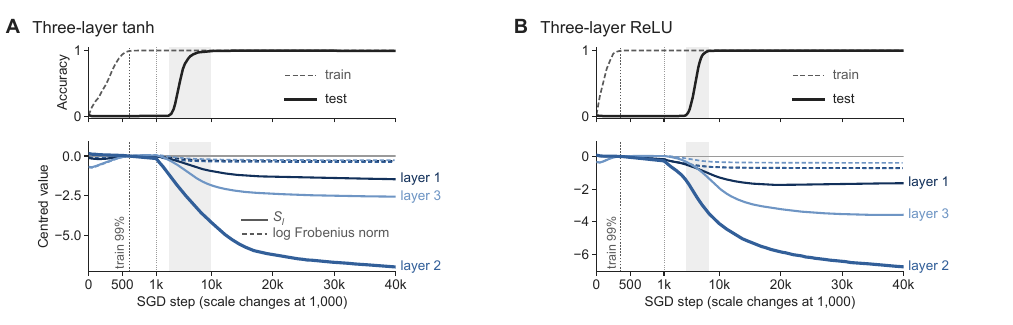}
\caption{Grokking on $(a + b) \bmod 59$ with SGD and weight decay, one run of each network,
drawn as Fig.~\ref{fig:grokking_main}.
Top: training accuracy (dashed) and test accuracy (solid).
Bottom: centred $S_l$ (solid) and centred log Frobenius norm of $W_l$ (dashed),
both $0$ at the step at which training accuracy reaches $99\%$ (dark dotted line).
In B the dashed lines of layers $1$ and $2$ nearly coincide.
Grey band: test accuracy rises from $1\%$ to $99\%$.
The horizontal scale changes at step $1{,}000$ (light dotted line).}
\label{fig:grokking}
\end{figure}
}

\subsection{Rounding the Weights during Training}
\label{app:quantization}

{
Rounding the weights to a grid is a perturbation close to isotropic,
while the minibatch noise changes $W_l$ along the directions occupied by the input of layer $l$ and not along the other directions
and lowers $A_l$ on average (Theorem~\ref{thm:alignment}).
This suggests pre-quantization:
round the weights a few times during training, continue training with SGD after each rounding,
and round once more at the end.
We test it on a ResNet-18 with group normalization trained on CIFAR-10
for $4 \times 10^5$ steps with learning rate $0.05$, momentum $0.9$, weight decay $5 \times 10^{-4}$
and batch size $128$; its test error before rounding is $9.70\%$.
From this state, each method trains for $2{,}000$ more steps,
with the learning rate decreasing linearly from $0.05$ to $0$, and with two random seeds.
Each output channel has one step size,
chosen among $46$ candidates to minimize the rounding error,
and the weights are rounded symmetrically to $3$, $7$ or $15$ values for $2$, $3$ or $4$ bits;
the parameters of the normalization layers are not rounded.
Pre-quantization rounds all weights $1$, $3$, $10$ or $30$ times at equally spaced steps.
Table~\ref{tab:quantization} gives the test error after the final rounding.
Without rounding, the error after the $2{,}000$ steps is $6.05\%$.
At $2$ bits, rounding once lowers the error from $33.3\%$ to $16.3\%$,
and rounding ten times lowers it to $9.8\%$;
at $4$ bits, rounding ten times gives $6.2\%$.
In a fully connected ReLU network with eight weight matrices and weight decay $0.001$,
at $4$ bits and after $2{,}000$ more steps with a constant learning rate,
the squared test loss after the final rounding is
$42.17$ without pre-quantization, $35.23$ after one rounding and $26.01$ after ten roundings,
averaged over $3$ random sequences of minibatches (unrounded: $12.29$).

\begin{table}[h]
\centering
\caption{Test error ($\%$) of ResNet-18 on CIFAR-10 after the final rounding,
mean $\pm$ std err over $2$ seeds.
Without rounding: $6.05 \pm 0.17$.}
\label{tab:quantization}
\small
\begin{tabular}{lccc}
\toprule
Method & $2$ bits & $3$ bits & $4$ bits \\
\midrule
Direct rounding of the trained weights & $28.92$ & $12.42$ & $10.56$ \\
No pre-quantization & $33.29 \pm 3.30$ & $8.41 \pm 0.36$ & $6.44 \pm 0.09$ \\
Rounded once & $16.25 \pm 0.33$ & $7.34 \pm 0.06$ & $6.44 \pm 0.10$ \\
Rounded $3$ times & $11.78 \pm 0.55$ & $7.43 \pm 0.07$ & $6.62 \pm 0.07$ \\
Rounded $10$ times & $9.79 \pm 0.18$ & $6.89 \pm 0.05$ & $6.22 \pm 0.11$ \\
Rounded $30$ times & $9.54 \pm 0.13$ & $7.01 \pm 0.06$ & $6.60 \pm 0.18$ \\
Quantization-aware training & $7.49 \pm 0.05$ & $6.62 \pm 0.07$ & $6.49 \pm 0.04$ \\
\bottomrule
\end{tabular}
\end{table}
}

\end{document}